\documentclass[10pt,twocolumn,letterpaper]{article}

\usepackage[pagenumbers]{cvpr} 

\usepackage{colortbl}
\usepackage{xcolor}
\definecolor{cvprblue}{rgb}{0.21,0.49,0.74}
\usepackage[pagebackref,breaklinks,colorlinks,allcolors=cvprblue]{hyperref}

\definecolor{cvprblue}{rgb}{0.21,0.49,0.74}
\definecolor{myblue}{RGB}{96,149,238} 
\definecolor{cvprblue}{rgb}{0.21,0.49,0.74}
\usepackage[pagebackref,breaklinks,colorlinks,allcolors=cvprblue]{hyperref}

\def\confName{CVPR}
\def\confYear{2027}

\title{ACA: \underline{A}daptive Action \underline{C}hunking for Efficient Vision-Language-Action \underline{A}synchronous Inference}

\author{%
  {\normalsize
    Sifan Zhou\textsuperscript{1*},\enspace
    Ao Li\textsuperscript{1,2},\enspace
    Hongbo Gao\textsuperscript{1,3},\enspace
    Yicheng Tang\textsuperscript{1,4},\enspace
    Yumeng Ji\textsuperscript{1,4},\enspace
    Zefan Feng\textsuperscript{1,5},\enspace
    Jianing Yang\textsuperscript{1,2},}\\
  {\normalsize
    Chenyang Ma\textsuperscript{6},\enspace
    Hanbin Zhao\textsuperscript{7},\enspace
    Zhi Tao\textsuperscript{1},\enspace
    Fengyu Yang\textsuperscript{1}}\\[0.15em]
  {\small
    \textsuperscript{1}Unix AI\quad
    \textsuperscript{2}Xi'an Jiaotong University\quad
    \textsuperscript{3}University of Sydney\quad
    \textsuperscript{4}Shanghai Jiao Tong University}\\
  {\small
    \textsuperscript{5}Harbin Institute of Technology\quad
    \textsuperscript{6}University of Oxford\quad
    \textsuperscript{7}Zhejiang University}\\
  {\small Project Page: \url{https://ai-lionel.github.io/ACA/}\qquad
    \textsuperscript{*}Corresponding author}%
}

\makeatletter
\iftoggle{cvprfinal}{%
  \patchcmd{\@maketitle}{\vskip .375in}{\vskip 0.125in}{}{}%
  \patchcmd{\@maketitle}{\vskip .5em}{\vskip .15em}{}{}%
  \patchcmd{\@maketitle}{\vspace*{24pt}}{\vspace*{5pt}}{}{}%
  \patchcmd{\@maketitle}{\vspace*{12pt}}{\vspace*{0pt}}{}{}%
  \patchcmd{\@maketitle}{\begin{tabular}[t]{c}}%
    {\begin{tabular}[t]{c}}{}{}%
}{}
\makeatother

\begin{document}
\maketitle
\begin{abstract}
In real-time vision-language-action (VLA) execution, adaptive action chunking determines not only how long the robot executes without new feedback, but also the time window available to hide the latency of the next asynchronous inference. Given the selected chunk length, the inference start time must be carefully scheduled: starting too early leads to stale observations and premature results that remain buffered until handover, whereas starting too late risks delaying the next prediction and stalling robot execution. We present \textbf{ACA}, a training-free framework for \textbf{\underline{A}daptive Action \underline{C}hunking for VLA \underline{A}synchronous Inference} that addresses these two sequentially dependent decisions. ACA first extracts action-level tail activity from intermediate states of a single flow matching denoising trajectory and selects the longest execution prefix within a cumulative risk budget. With the execution boundary fixed, it then minimizes an asymmetric empirical timing cost over recent latency samples to balance late-arrival waiting against early-result buffering. At handover, ACA aligns the new prediction with executed actions while preserving the pretrained policy and its decoder. In simulation, ACA achieves $1.30$--$1.57\times$ end-to-end speedups while maintaining comparable success rates. In real-world experiments, ACA improves average success by \textbf{6 percentage points} and achieves a \textbf{1.66$\times$} end-to-end speedup over $\pi_{0.5}$.
\end{abstract}
    
\section{Introduction}
\label{sec:intro}

\begin{figure}[t]
    \centering
    \includegraphics[width=\linewidth]{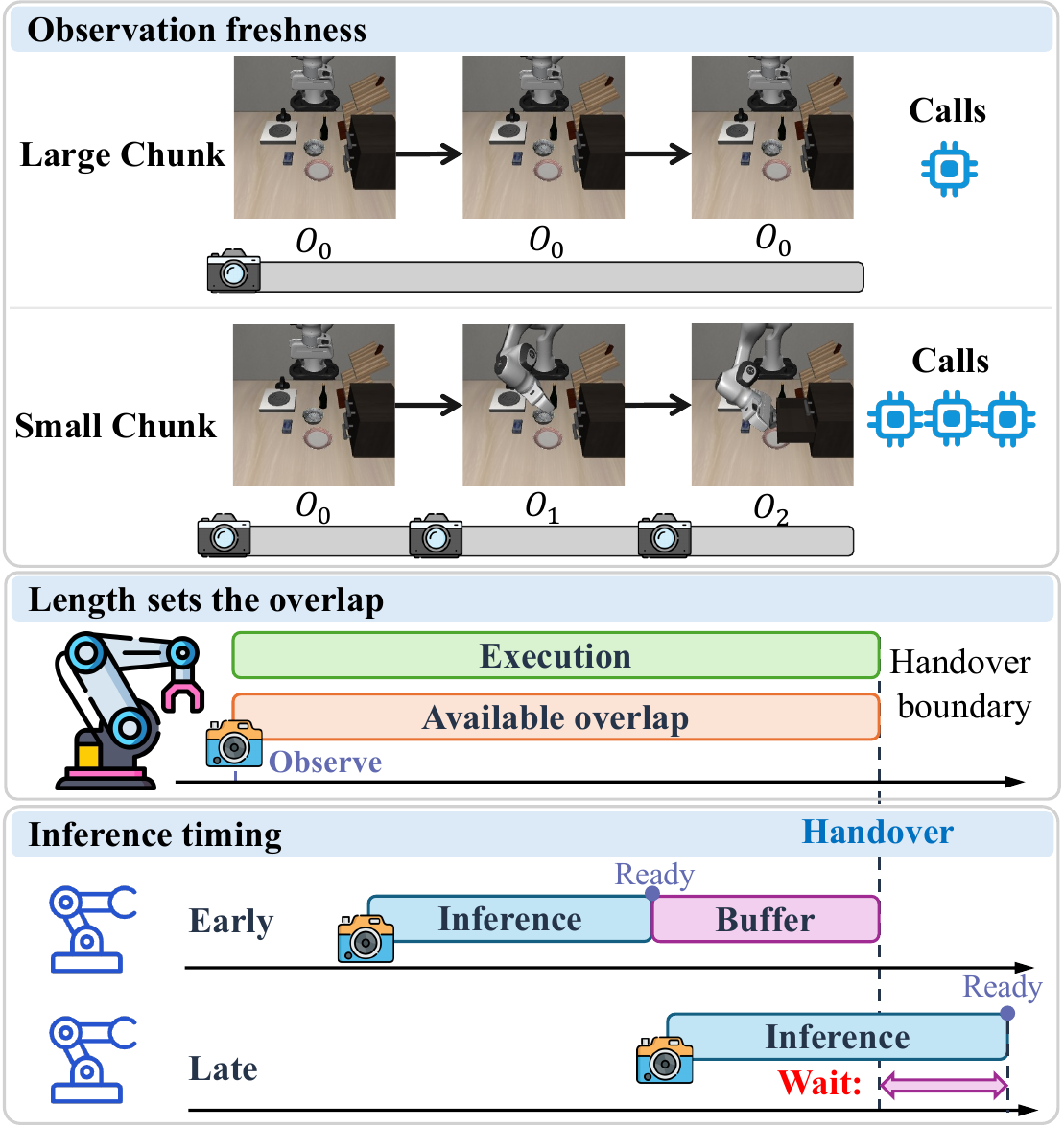}
    \caption{Execution and feedback. Large chunks reduce calls but retain older observations, whereas small chunks refresh feedback more often. Execution length and inference start time determine the overlap before handover.}
    \label{fig:motivation}
    \vspace{-2mm}
\end{figure}

Vision-language-action (VLA) policies map images and language instructions to robot controls by learning from robot demonstrations and heterogeneous visual or semantic data \cite{survey_openvla,pi05,survey_univla}. Flow Matching and diffusion action experts enable these models to generate continuous action sequences \cite{flowmatching,survey_pi0,survey_dexvla,survey_avavla,survey_cotvla,bagelvla}. Action chunking is a core technique for robotic manipulation, allowing a policy to predict a sequence of actions from each observation and execute them consecutively without replanning at every step \cite{act,diffusionpolicy}. While this promotes motion continuity and reduces replanning overhead, the chunk length involves an inherent tradeoff: large chunks limit responsiveness to environmental changes and execution deviations, whereas small chunks require more frequent replanning, potentially disrupting continuity and causing abrupt or jerky motions.

Adaptive action chunking addresses this tradeoff by adjusting the execution length according to prediction evidence \cite{aac,autohorizon,dvac,geoaac}. However, in real-time execution, determining how many actions to execute is only part of the problem. The selected chunk length also determines how long the current prediction remains active and, consequently, the time window available to overlap the next policy inference with ongoing execution. Thus, the execution-length decision directly establishes the temporal window for the subsequent asynchronous inference.

Asynchronous inference overlaps the next policy call with execution of the current chunk, as in real-time chunking (RTC) \cite{rtc}. Given a selected execution length, the request start time determines how the available inference window is used. Starting inference too early provides more time for computation but captures an older observation, and the resulting prediction may return well before handover and remain buffered. Starting too late captures a fresher observation but leaves less time for inference, potentially causing the robot to wait at the handover boundary (Fig.~\ref{fig:motivation}). Therefore, selecting an appropriate chunk length must be followed by scheduling the next inference start time according to the resulting execution window.

We present ACA, a training-free framework that makes two sequentially dependent decisions. First, it estimates action-level tail activity from intermediate states of a single Flow Matching denoising trajectory and selects the longest feasible execution prefix under a cumulative risk budget, thereby establishing the handover boundary and available inference window. Given this boundary, ACA determines the next observation and inference start time by minimizing an asymmetric empirical timing cost over recent inference latencies and action durations, balancing late-arrival waiting against early-result buffering. At handover, it aligns the new prediction with execution progress by removing expired action positions and re-evaluating risk on the remaining suffix. Throughout this process, ACA preserves the pretrained policy, denoising procedure, and action decoder.

\begin{figure}[t]
    \centering
    \includegraphics[width=\linewidth]{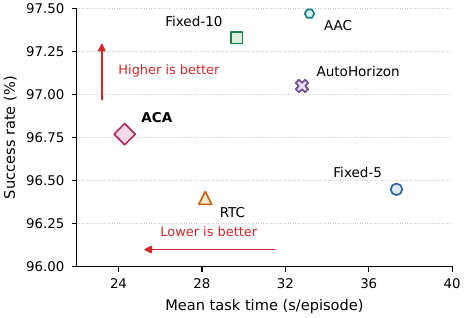}
    \caption{Success--time tradeoff on LIBERO~\cite{libero} with $\pi_{0.5}$~\cite{pi05}. Points show overall task success and mean end-to-end task execution time for the six methods.}
    \label{fig:success_time}
\end{figure}

Across simulation benchmarks, ACA achieves $1.30$--$1.57\times$ end-to-end speedups while maintaining comparable success rates. On real-world tasks, ACA improves average success by 6 percentage points and achieves a $1.66\times$ speedup over $\pi_{0.5}$. Figure~\ref{fig:success_time} illustrates the success--time tradeoff on LIBERO, and we further analyze ACA's runtime behavior. Our contributions are summarized as follows:
\begin{itemize}
    \item A risk-aware chunking strategy that selects the longest feasible execution prefix under a cumulative tail-activity budget derived from a single Flow Matching trajectory.
    \item A delay-aware asynchronous scheduler that minimizes an asymmetric empirical timing cost using online latency and action-duration measurements.
    \item An extensive evaluation across simulation benchmarks and real-world robotic tasks, demonstrating improvements in end-to-end execution efficiency while maintaining task success.
\end{itemize}

\section{Related Work}
\label{sec:related}

\subsection{Adaptive Action Chunking}
Action chunking enables a policy to predict a sequence of controls in one inference call and execute them consecutively before replanning. ACT learns temporally consistent action sequences for bimanual manipulation, InterACT models inter-arm dependencies, and Diffusion Policy executes a prefix of the predicted sequence before replanning~\cite{act,interact,diffusionpolicy}. Recent studies further investigate adaptive execution lengths to balance action consistency and responsiveness. BID resamples action chunks to improve continuity, AAC selects execution lengths based on entropy across sampled predictions, and Mixture of Horizons exploits agreement across different prediction horizons~\cite{survey_bid,aac,moh}. Another line of work estimates execution lengths from signals within a single policy prediction. AutoHorizon uses action-token self-attention~\cite{autohorizon}, while other approaches exploit action-to-observation cross-attention entropy or low-speed regions in predicted motion~\cite{knowingstop,pace}. Recent denoising-based methods include DVAC, which measures variance in late clean-action estimates, GeoAAC, which evaluates accumulated geometric changes across candidate prefixes, and ChunkTrust, which combines spectral stability, cross-chunk continuity, and an online Beta posterior~\cite{dvac,geoaac,chunktrust}. These methods explore different prediction signals and decision rules for adapting action execution lengths at inference time.

\subsection{Asynchronous Inference}

Asynchronous inference overlaps policy computation with ongoing robot execution to reduce waiting at action-chunk boundaries. Real-time chunking (RTC) uses prefix inpainting to generate continuations consistent with committed actions~\cite{rtc}. Subsequent methods explore different mechanisms for maintaining action continuity under inference delays: Legato learns native action continuation, Reuse-then-Refine improves continuity between latent chunks, and AR-VLA maintains action history across perception updates~\cite{survey_legato,highfreqchunks,arvla}. Complementary streaming approaches expose intermediate computation or overlap different inference stages. Diffusion Forcing and variable-noise diffusion policies maintain partially denoised action buffers, while Streaming Flow Policy and Reflex progressively generate actions or overlap visual encoding with action generation~\cite{diffusionforcing,streamingdiffusion,streamingflow,survey_reflex_vla}. Recent methods also investigate adaptive scheduling through scene-change triggers, anticipatory execution modeling, and barrier-guided corrections~\cite{react,futurertc,freebar}. Another direction reduces the computational latency of individual policy calls through compact architectures and latent planning, parallel decoding and action tokenization, caching, pruning, and quantization~\cite{survey_flower,survey_evo1,survey_fastthinkact,survey_openvla_oft,survey_fast_tokenizer,survey_vqvla,survey_vla_cache,survey_efficientvla,survey_ecovla,survey_quantvla,sparseactiondiffusion}. Distillation, consistency models, and mean-velocity prediction further reduce generation steps, while retrieved priors and previous actions provide informative initializations~\cite{consistencypolicy,onedp,flowpolicy,omp,optimusvla,actiontoaction}. Beyond VLA systems, real-time scheduling and inference serving formalize computational timing constraints~\cite{liulayland,clockwork}, while earliness--tardiness optimization provides a framework for balancing early and late completion costs~\cite{survey_baker,regressionquantiles}.
\section{Method}
\label{sec:method}

\begin{figure*}[t]
\centering
\includegraphics[width=\textwidth]{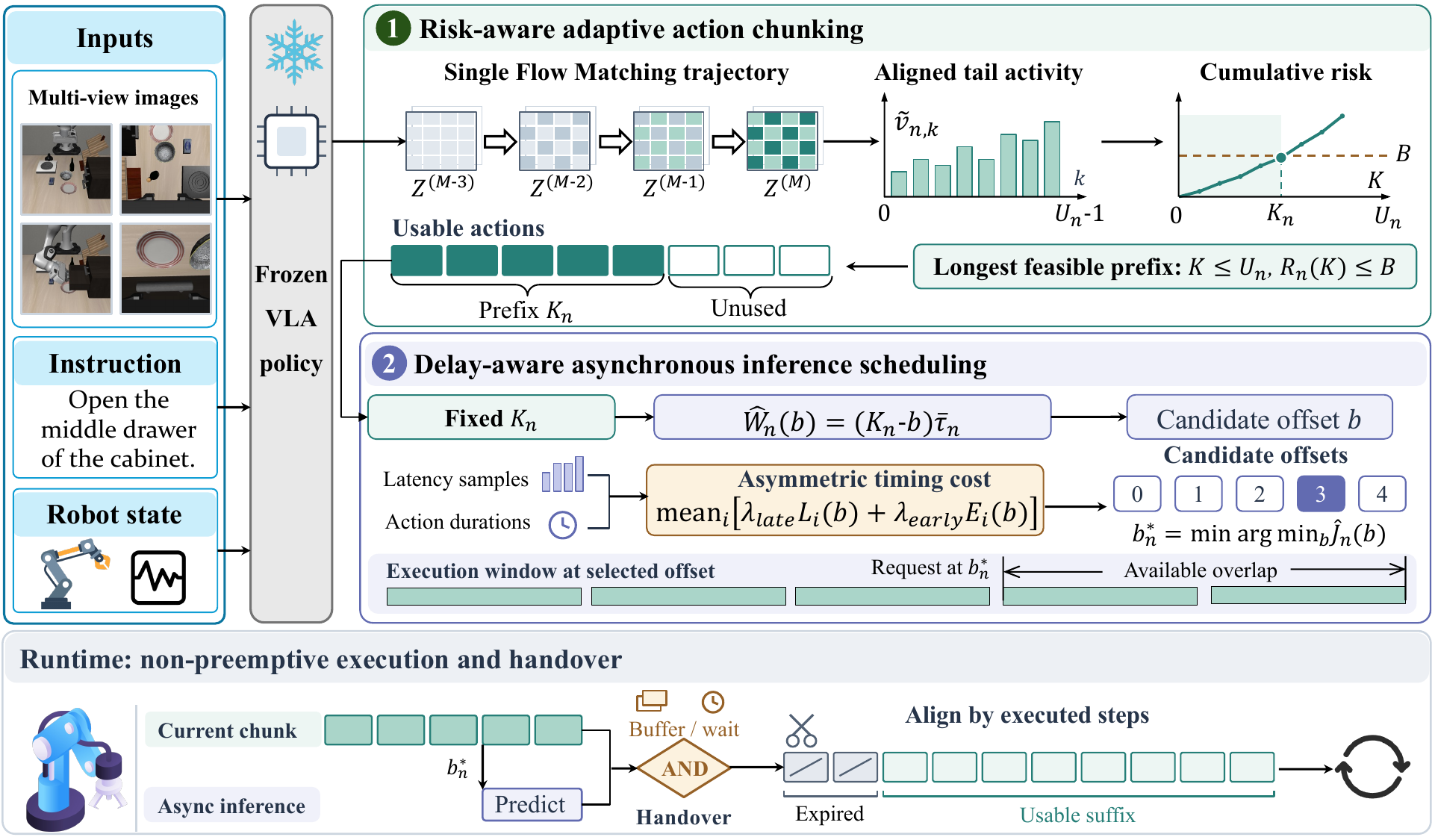}
\caption{Overview of ACA. Risk-aware action chunking selects the execution length, while delay-aware scheduling determines the next inference start time. Both decisions are coordinated through the handover boundary, followed by suffix alignment and risk rechecking.}
\label{fig:overview}
\end{figure*}

ACA determines how many actions to execute from the current prediction and when to request the next one (Fig.~\ref{fig:overview}). It makes these decisions sequentially. Risk-aware action chunking first selects the execution length and fixes the handover boundary. Delay-aware scheduling then selects the inference start time within the resulting execution window. Appendix details the execution and handover semantics, and also presents the complete algorithm.


\subsection{Problem Formulation}
\label{sec:formulation}
Let $\pi_\theta$ denote a frozen VLA policy. Given a visual observation $o_j$, robot state $x_j$, and instruction $g$, request $j$ predicts a sequence of $H$ actions:
\vspace{-2mm}
\begin{equation}
\begin{aligned}
A_j=\pi_\theta(o_j,x_j,g)
=(a_{j,0},\ldots,a_{j,H-1}).
\label{eq:policy}
\end{aligned}
\end{equation}
For a Flow Matching policy with $M$ integration updates, we also record its intermediate states:
\vspace{-1mm}
\begin{equation}
Z_j^{(0)},Z_j^{(1)},\ldots,Z_j^{(M)},
\qquad Z_j^{(m)}\in\mathbb{R}^{H\times d_a},
\label{eq:trajectory}
\end{equation}
where $d_a$ is the action dimension and $z_{j,k,d}^{(m)}$ denotes entry $(k,d)$ of $Z_j^{(m)}$. These states are represented in the model's action coordinates, and the original decoder maps $Z_j^{(M)}$ to $A_j$. ACA leaves both the generation process and action decoder unchanged.

We distinguish the execution index from wall-clock time. The execution index counts completed actions and advances only when an action finishes. Inference latency and action duration are measured in wall-clock time. Let $s_n$ denote the execution index at which chunk $n$ begins. The scheduler makes two sequential decisions. First, it selects the execution length $K_n$. Given this length, it then selects the offset $b_n$ at which the next inference request is submitted:
\vspace{-2mm}
\begin{align}
K_n,\qquad b_n\in{0,\ldots,K_n-1}.
\label{eq:decisions}
\end{align}
Here, $K_n$ is the number of actions to execute, and $b_n$ counts the actions completed before the next request is submitted. The planned handover boundary and the next observation anchor are:
\vspace{-2mm}
\begin{align}
c_n=s_n+K_n,\qquad q_n=s_n+b_n.
\label{eq:boundary}
\end{align}
At execution index $q_n$, the runtime captures an observation and robot-state snapshot and submits the next request while the current chunk continues executing. Each request retains its observation anchor $u_j$; the new request is anchored at $q_n$. At most one asynchronous request is in flight. Thus, $K_n$ determines the handover boundary and the available inference window, while $b_n$ determines when the next request uses that window.

\subsection{Risk-aware Adaptive Action Chunking}
\label{sec:risk}

\paragraph{Action-level tail activity.}
The first stage estimates execution risk from changes observed during policy generation. For action position $k$ in request $j$, we define the normalized magnitude of an adjacent-state update as
\begin{equation}
\delta_{j,k}^{(m)}=
\sqrt{\frac{1}{d_a}\sum_{d=1}^{d_a}
\left(\frac{z_{j,k,d}^{(m)}-z_{j,k,d}^{(m-1)}}
{\sigma_d+\epsilon}\right)^2}.
\label{eq:update}
\end{equation}
Here, $\sigma_d>0$ is a fixed per-dimension scale estimated from development data, and $\epsilon>0$ stabilizes normalization. This scaling accounts for differences in action-coordinate ranges. We average the final $M_{\mathrm{tail}}$ updates to obtain the tail activity:
\vspace{-2mm}
\begin{equation}
\begin{aligned}
v_{j,k}=\frac{1}{M_{\mathrm{tail}}}
\sum_{m=M-M_{\mathrm{tail}}+1}^{M}\delta_{j,k}^{(m)}.
\label{eq:activity}
\end{aligned}
\end{equation}
We use $1\leq M_{\mathrm{tail}}\leq M$. A larger $v_{j,k}$ indicates greater residual activity at action position $k$ near the end of generation, suggesting that the corresponding prediction is still undergoing substantial refinement. We use this quantity as a relative execution-risk proxy derived from a single denoising trajectory, rather than as a calibrated measure of action uncertainty or prediction error. No additional candidate sampling is required.

\vspace{-1mm}
\paragraph{Alignment to the usable suffix.}
Because inference overlaps execution, some predicted actions may expire before the corresponding prediction is adopted. Position $k$ in request $j$ is anchored at execution index $u_j+k$. When chunk $n$ adopts request $j_n$, the expired prefix and remaining suffix length are:
\vspace{-2mm}
\begin{equation}
\begin{aligned}
\ell_n=s_n-u_{j_n},\qquad U_n=H-\ell_n.
\label{eq:suffix-length}
\end{aligned}
\end{equation}
The first $\ell_n$ predicted actions have already expired. If $U_n>0$, we reindex the remaining actions and their activities as
\vspace{-1mm}
\begin{equation}
\begin{aligned}
\widetilde a_{n,k}&=a_{j_n,\ell_n+k},
\widetilde v_{n,k}&=v_{j_n,\ell_n+k},
\end{aligned}
\label{eq:suffix}
\end{equation}
where $k=0,\ldots,U_n-1$. Risk is evaluated only on this aligned suffix, restricting the budget to executable actions. Alignment uses executed-action count rather than wall-clock time, so waiting for a late inference result does not expire additional action positions. See Appendix for handover semantics.

\paragraph{Longest prefix under a cumulative budget.}
For a usable prefix of length $K$, its cumulative activity is
\vspace{-2mm}
\begin{equation}
\begin{aligned}
R_n(K)=\sum_{k=0}^{K-1}\widetilde v_{n,k}.
\label{eq:risk}
\end{aligned}
\end{equation}
Given a set of legal positive integer lengths $\mathcal K$ and a fixed budget $B\geq0$, we define the feasible set and select its longest member:
\vspace{-2mm}
\begin{align}
    \mathcal F_n&=\{K\in\mathcal K:K\leq U_n,\ R_n(K)\leq B\},
    \label{eq:feasible}\\
    K_n&=\max\mathcal F_n.
    \label{eq:length}
\end{align}
Since each activity value is nonnegative, cumulative risk is nondecreasing with prefix length. All candidate risks can therefore be computed using prefix sums, and the longest feasible prefix can be identified by scanning the legal lengths. Lower activity permits longer execution, whereas higher activity exhausts the budget sooner.

The budget remains fixed during execution and is not relaxed to accommodate inference latency. If $U_n\leq0$ or $\mathcal F_n=\varnothing$, ACA requests a fresh prediction synchronously at the current execution index. Bounded replanning either finds a feasible prefix or terminates with planning failure (see Appendix); it does not force a minimum-length action.

\subsection{Delay-aware Asynchronous Inference Scheduling}
\label{sec:timing}

\paragraph{Online latency and execution-window estimates.}
Once $K_n$ is fixed, the second stage determines when to submit the next inference request. Let $\mathcal D_n=(D_{n,1},\ldots,D_{n,N_n})$ denote the recent completed request latencies, measured from submission until both the action sequence and its risk signals are ready for handover. These end-to-end measurements include observation processing, action generation, and result preparation. We also maintain a window of recent action durations with mean $\bar\tau_n$.

At candidate offset $b$, the remaining number of actions before handover is $K_n-b$. We estimate the corresponding available inference window in wall-clock time as
\begin{equation}
\begin{aligned}
\widehat W_n(b)=(K_n-b)\bar\tau_n,
\qquad b\in{0,\ldots,K_n-1}.
\label{eq:window}
\end{aligned}
\end{equation}
This estimate uses the recent mean action duration as a lightweight approximation of the remaining execution time. Both windows retain at most $N_w$ samples, including repeated values, and discard the oldest sample when full. Premeasured samples ensure $1\leq N_n\leq N_w$ and $\bar\tau_n>0$. Appendix describes their initialization.

\paragraph{Asymmetric empirical timing cost.}
Let $[x]+=\max(x,0)$. For latency sample $D{n,i}$, the predicted late-arrival waiting time and early-result buffering time at offset $b$ are
\begin{align}
    L_{n,i}(b)&=[D_{n,i}-\widehat W_n(b)]_+,
    \label{eq:late}\\
    E_{n,i}(b)&=[\widehat W_n(b)-D_{n,i}]_+.
    \label{eq:early}
\end{align}

We define the asymmetric empirical timing cost as
\begin{equation}
\begin{aligned}
\widehat J_n(b)=\frac{1}{N_n}\sum{i=1}^{N_n}
\left[
\lambda_{\mathrm{late}}L_{n,i}(b)
+\lambda_{\mathrm{early}}E_{n,i}(b)
\right],
\label{eq:cost}
\end{aligned}
\end{equation}
where $\lambda_{\mathrm{late}}>0$ and $\lambda_{\mathrm{early}}>0$ weight the two costs. A larger $\lambda_{\mathrm{late}}$ favors earlier requests to reduce waiting, whereas a larger $\lambda_{\mathrm{early}}$ discourages requests that return too far ahead of handover. The early-buffering term penalizes predictions that become ready well before the handover boundary. Although earlier requests also produce older observations, this objective does not explicitly model observation staleness or its effect on prediction quality.

ACA enumerates the finite candidate set and selects the offset with the minimum empirical cost:
\begin{align}
b_n^*=
\min\underset{b\in{0,\ldots,K_n-1}}{\operatorname{arg,min}}
\widehat J_n(b).
\label{eq:offset}
\end{align}
The earliest offset is selected when multiple candidates attain the same minimum. The selected execution length $K_n$ remains unchanged. Execution is non-preemptive: an early result is buffered until the planned boundary, while a late result causes the robot to wait at that boundary. The current chunk is never extended beyond its selected prefix. The next observation anchor is consequently $q_n=s_n+b_n^*$.

\paragraph{Interpretation through latency quantiles.}
The timing objective has a quantile interpretation under an offset-independent latency distribution. Let $D$ have finite mean and cumulative distribution function $F_D$. In the continuous, unconstrained relaxation of Eq.~\eqref{eq:cost}, the optimal overlap satisfies
\begin{equation}
w^*=F_D^{-1}!\left(
\frac{\lambda_{\mathrm{late}}}
{\lambda_{\mathrm{late}}+\lambda_{\mathrm{early}}}
\right),
\label{eq:quantile}
\end{equation}
where $F_D^{-1}$ denotes the generalized inverse (see Appendix). The relative weights determine the target latency quantile, while the latency distribution determines its time value. ACA does not fit a latency distribution or solve this relaxation at runtime; it directly enumerates legal offsets and minimizes the empirical objective in Eq.~\eqref{eq:offset}. If inference latency exceeds the execution window even at the earliest request offset, handover waiting is unavoidable.

\section{Experiments}
\label{sec:experiments}
We evaluate ACA in both simulation and real-world settings, focusing on task success and end-to-end execution efficiency. In simulation, we compare $\pi_{0.5}$ and GR00T N1.7 on LIBERO, and $\pi_{0.5}$ on LIBERO-Pro and RoboCasa365. We also conduct component ablations to evaluate the effectiveness of each stage. Finally, we evaluate $\pi_{0.5}$ with ACA on three physical manipulation tasks.

\begin{table*}[t]
    \centering
    \caption{Success and end-to-end task execution speedup on LIBERO. Each suite and All report success rate (\%) / speedup ($\times$). Speedups use Fixed-5 for $\pi_{0.5}$ and Native-8 for GR00T N1.7 as references. Each GR00T ratio uses the reported mean times for the corresponding column. The rightmost column reports overall mean seconds per episode.}
    \label{tab:main}
    \begin{tabular*}{\textwidth}{@{\extracolsep{\fill}}l@{}l@{}c@{}c@{}c@{}c@{}c@{}c@{}}
        \toprule
        & & \multicolumn{5}{c}{Success rate (\%) / End-to-end speedup ($\times$) $\uparrow$} & \\
        \cmidrule(lr){3-7}
        Model & Method & Spatial & Object & Goal & Long & All & Mean time (s) $\downarrow$ \\
        \midrule
        \raisebox{\dimexpr-2.5\normalbaselineskip-1pt\relax}[0pt][0pt]{$\pi_{0.5}$} & Fixed-5 & 98.27 / 1.00 & 98.93 / 1.00 & 96.93 / 1.00 & 91.67 / 1.00 & 96.45 / 1.00 & 37.33 \\
         & Fixed-10 & \textbf{98.93} / 1.20 & \textbf{99.60} / 1.32 & 97.40 / 1.22 & 93.40 / 1.28 & 97.33 / 1.26 & 29.68 \\
         & RTC~\cite{rtc} & 98.13 / \textbf{1.42} & 98.80 / 1.25 & 96.33 / 1.46 & 92.33 / 1.26 & 96.40 / 1.33 & 28.16 \\
         & AutoHorizon~\cite{autohorizon} & \textbf{98.93} / 1.10 & 98.53 / 1.16 & 97.60 / 1.12 & 93.13 / 1.16 & 97.05 / 1.14 & 32.80 \\
         & AAC~\cite{aac} & 98.80 / 1.07 & 99.00 / 1.14 & 97.40 / 1.09 & \textbf{94.67} / 1.17 & \textbf{97.47} / 1.13 & 33.16 \\
        \addlinespace[2pt]
         \rowcolor{myblue!18} & \textbf{ACA (ours)} & 98.21 / 1.31 & 98.47 / \textbf{1.73} & \textbf{97.93} / \textbf{1.50} & 92.47 / \textbf{1.61} & 96.77 / \textbf{1.54} & \textbf{24.30} \\
        \midrule
        \raisebox{\dimexpr-4\normalbaselineskip-1pt\relax}[0pt][0pt]{GR00T N1.7} & Native-8 & \textbf{97.20} / 1.00 & 95.93 / 1.00 & 95.53 / 1.00 & \textbf{88.40} / 1.00 & 94.27 / 1.00 & 47.56 \\
         & Fixed-2 & 94.73 / 0.86 & 88.60 / 0.64 & 90.40 / 0.78 & 78.53 / 0.75 & 88.07 / 0.76 & 62.94 \\
         & Fixed-4 & 96.53 / 0.98 & 92.73 / 0.87 & 93.87 / 0.89 & 82.73 / 0.82 & 91.47 / 0.87 & 54.56 \\
         & Fixed-12 & \textbf{97.20} / 1.06 & \textbf{97.27} / 1.04 & \textbf{96.33} / 1.12 & 87.20 / 1.03 & \textbf{94.50} / 1.06 & 44.87 \\
         & Fixed-16 & 96.07 / 0.95 & 96.73 / 1.04 & 95.40 / 1.12 & 85.87 / 1.00 & 93.52 / 1.02 & 46.51 \\
         & RTC~\cite{rtc} & 88.73 / 0.98 & 89.93 / 1.01 & 89.47 / 0.99 & 71.87 / 0.97 & 85.00 / 0.98 & 48.33 \\
         & AutoHorizon~\cite{autohorizon} & 96.93 / 1.02 & 96.27 / 1.02 & 95.53 / 1.13 & 85.87 / 0.96 & 93.65 / 1.02 & 46.77 \\
         & AAC~\cite{aac} & 96.53 / 0.96 & 97.07 / 1.01 & 95.13 / 0.93 & 87.00 / 0.98 & 93.93 / 0.97 & 49.08 \\
        \addlinespace[2pt]
         \rowcolor{myblue!18} & \textbf{ACA (ours)} & 96.67 / \textbf{1.29} & 97.13 / \textbf{1.47} & 95.27 / \textbf{1.49} & 84.00 / \textbf{1.28} & 93.27 / \textbf{1.36} & \textbf{35.06} \\
        \bottomrule
    \end{tabular*}
    \vspace{-3mm}
\end{table*}

\subsection{Experimental Setup}
\label{sec:setup}
\paragraph{Tasks and policies.}
Table~\ref{tab:main} reports Spatial, Object, Goal, and Long from LIBERO~\cite{libero}, which also provide the original tasks and initial states for LIBERO-Plus~\cite{liberoplus}. We compare methods within each policy. The detailed $\pi_{0.5}$ runtime analysis uses the isolated-GPU ACA rerun with a frozen LIBERO checkpoint~\cite{pi05}, prediction horizon $H=10$, action dimension $d_a=7$, and $M=10$ Flow Matching updates. The policy receives two $256\times256$ camera views, robot state, and a language instruction. This runtime run covers 10 tasks per suite, 50 initial states per task, and three seed pairs, for 6,000 episodes. Its action limits for Spatial, Object, Goal, and Long are 220, 280, 300, and 520, respectively. The RoboCasa365 evaluation comprises 90 Atomic Seen, 80 Composite Seen, and 80 Composite Unseen episodes in total.

\paragraph{Runtime and calibration.}
All $\pi_{0.5}$ LIBERO baselines and ACA are evaluated under the same hardware, process configuration, rendering method, inference mode, and load conditions. The runtime evaluation uses unpaced CPU simulation with OSMesa rendering and GPU inference in PyTorch eager mode; suites run serially on one assigned GPU. ACA uses $\mathcal K=\{1,\ldots,10\}$, $M_{\mathrm{tail}}=3$, $N_w=64$, and $(\lambda_{\mathrm{late}},\lambda_{\mathrm{early}})=(4,1)$. The frozen budget $B=2.166$ (rounded) is the 95th percentile of aligned five-action prefix activity (see Appendix). The latency window starts with 20 preflight samples. The $\pi_{0.5}$ LIBERO results use the complete 6,000-episode evaluation set for each method.

\paragraph{Real-world setup.}
We use an ARX X5 robotic arm for Fruit-to-Pot, Cube-to-Cup, and Stack Cups. Two RGB cameras provide third-person scene observations and wrist-mounted local observations. Starting from pretrained $\pi_{0.5}$, we independently fine-tune a policy for each task using 100 demonstrations. Appendix details demonstration collection, fine-tuning, and the remaining evaluation settings.

\paragraph{Metrics.}
The primary efficiency metric is \emph{End-to-End Task Execution Speedup}. For method $m$ and reference $r$ evaluated on a matched episode set $\mathcal E$, define as:
\vspace{-2mm}
\begin{equation}
\begin{aligned}
    S_{\mathrm{E2E}}(m;r)=
    \frac{\sum_{i\in\mathcal E}T_{\mathrm{task}}(r,i)}
         {\sum_{i\in\mathcal E}T_{\mathrm{task}}(m,i)},
    \label{eq:speedup}
\end{aligned}
\end{equation}
The documented $\pi_{0.5}$ runtime evaluation measures wall-clock time from the first settled observation to the terminal action, including inference, scheduling, execution, and handover waits. It excludes reset, settling, warmup, loading, and post-termination request draining. Table~\ref{tab:main} uses the reported $\pi_{0.5}$ ratios relative to Fixed-5. For GR00T N1.7, we divide the Native-8 mean time by the method mean time for the same suite. The overall ratio uses the reported overall means. For LIBERO-Pro and RoboCasa365, speedups use the Fixed-5 mean time divided by the corresponding method mean, including the RoboCasa365 overall column. We report success alongside timing to capture the tradeoff between completion rate and execution time.

\vspace{-2mm}
\paragraph{Baselines.}
\label{sec:baselines}
\textbf{Fixed-$h$} executes up to $h$ actions per prediction, and \textbf{Native-8} is the GR00T N1.7 reference at $h=8$.
\textbf{RTC} uses gradient-based prefix guidance to continue the committed actions~\cite{rtc}. In the documented $\pi_{0.5}$ LIBERO setup, it starts inference at the beginning of a five-action chunk and uses guidance weight $\beta=5$.
\textbf{AutoHorizon} selects the synchronous execution length from action-token attention~\cite{autohorizon}. The $\pi_{0.5}$ LIBERO configuration uses attention at the third denoising step with the bidirectional soft pointer.
\textbf{AAC} selects the synchronous execution length from entropy across candidate chunks~\cite{aac}. Both AutoHorizon and AAC serve as adaptive chunking baselines.

\subsection{Overall Results}
\label{sec:simulation}
\label{sec:results}

\begin{table}[t]
    \centering
    \caption{Performance of $\pi_{0.5}$ on LIBERO-Pro. Time is mean end-to-end task execution time per episode.}
    \label{tab:libero_pro}
    \begin{tabular*}{\linewidth}{@{\extracolsep{\fill}}l@{}c@{}c@{}c@{}}
        \toprule
        Method & Success (\%) $\uparrow$ & Time (s) $\downarrow$ & Speedup ($\times$) $\uparrow$ \\
        \midrule
        Fixed-5 & 58.47 & 53.77 & 1.00 \\
        Fixed-10 & 59.13 & 45.75 & 1.18 \\
        RTC~\cite{rtc} & 56.43 & 43.41 & 1.24 \\
        AutoHorizon~\cite{autohorizon} & 59.00 & 49.03 & 1.10 \\
        AAC~\cite{aac} & \textbf{59.15} & 48.19 & 1.12 \\
        \addlinespace[2pt]
        \rowcolor{myblue!18} \textbf{ACA (Ours)} & 58.94 & \textbf{34.34} & \textbf{1.57} \\
        \bottomrule
    \end{tabular*}
    \vspace{-3mm}
\end{table}

\begin{table*}[t]
    \centering
    \caption{Success and end-to-end task execution speedup for $\pi_{0.5}$ on RoboCasa365. Entries give success rate (\%) / speedup ($\times$) relative to Fixed-5; the final column gives overall mean time.}
    \label{tab:robocasa}
    \begin{tabular*}{\textwidth}{@{\extracolsep{\fill}}lccccc@{}}
        \toprule
        & \multicolumn{4}{c}{Success rate (\%) / End-to-end speedup ($\times$) $\uparrow$} & \\
        \cmidrule(lr){2-5}
        Method & \shortstack{Atomic Seen\\(90 episodes)} & \shortstack{Composite Seen\\(80 episodes)} & \shortstack{Composite Unseen\\(80 episodes)} & \shortstack{All\\(250 episodes)} & Mean time (s) $\downarrow$ \\
        \midrule
        Fixed-5 & 50.00 / 1.00 & 8.75 / 1.00 & 3.75 / 1.00 & 22.00 / 1.00 & 130.26 \\
        Fixed-10 & 54.44 / 1.21 & 10.00 / 1.16 & 1.25 / 1.14 & 23.20 / 1.16 & 112.66 \\
        RTC~\cite{rtc} & 55.56 / \textbf{1.51} & \textbf{18.75} / \textbf{1.34} & \textbf{6.25} / 1.05 & \textbf{28.00} / 1.19 & 109.82 \\
        AutoHorizon~\cite{autohorizon} & 55.56 / 1.42 & 15.00 / 1.29 & 5.00 / 1.09 & 26.40 / 1.19 & 109.73 \\
        AAC~\cite{aac} & 50.00 / 1.16 & 8.75 / 1.15 & 5.00 / 1.14 & 22.40 / 1.15 & 113.74 \\
        \addlinespace[2pt]
        \rowcolor{myblue!18} \textbf{ACA (Ours)} & \textbf{62.22} / 1.44 & 11.25 / 1.29 & 3.75 / \textbf{1.29} & 27.20 / \textbf{1.30} & \textbf{99.96} \\
        \bottomrule
    \end{tabular*}
    \vspace{-2mm}
\end{table*}

\vspace{-2mm}

\begin{figure*}[!t]
    \centering
    \includegraphics[width=\textwidth]{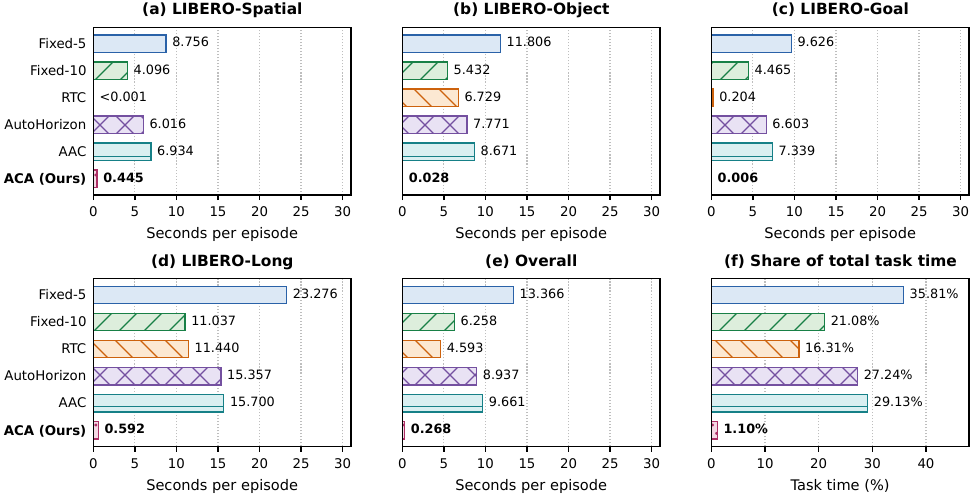}
    \caption{ACA records the lowest pooled boundary waiting. Mean boundary-wait time for each LIBERO suite (a--d) and all episodes (e); (f) accumulated waiting divided by accumulated task time. Each method uses the complete 6,000-episode evaluation set under the same hardware and runtime conditions.}
    \label{fig:boundary_wait}
\end{figure*}

\paragraph{LIBERO results.}
ACA records the shortest overall mean task time within each policy group (Table~\ref{tab:main}). With $\pi_{0.5}$, it achieves 96.77\% success in 24.30\,s per episode, a $1.54\times$ speedup over Fixed-5. It has the fastest execution on Object, Goal, and Long, while RTC is fastest on Spatial. ACA also has the highest Goal success rate (97.93\%). AAC leads in overall success at 97.47\%. With GR00T N1.7, ACA records 93.27\% overall success and 35.06\,s per episode, a $1.36\times$ speedup over Native-8. ACA has the shortest mean time in all four suites. Its overall success is 1.00 percentage point below Native-8, with the largest drop on Long (84.00\% versus 88.40\%). Fixed-12 has the highest overall success at 94.50\%. Overall, ACA achieves the lowest mean execution time across both policy settings.

\vspace{-2mm}

\begin{table}[!ht]
    \centering
    \caption{Ablations of ACA with $\pi_{0.5}$ on LIBERO.}
    \label{tab:ablation}
    \begin{tabular*}{\linewidth}{@{\extracolsep{\fill}}lcc@{}}
        \toprule
        Variant & \shortstack{Success /\\Speedup $\uparrow$} & Time (s) $\downarrow$ \\
        \midrule
        Fixed-5 (sync.) & 96.45 / 1.00 & 37.33 \\
        Naive Async & 94.42 / \textbf{1.57} & \textbf{23.79} \\
        \midrule
        w/o delay-aware scheduling & 95.87 / 1.55 & 24.15 \\
        w/o adaptive chunking & 94.79 / 1.54 & 24.22 \\
        \rowcolor{myblue!18}\textbf{ACA (Ours)} & \textbf{96.77} / 1.54 & 24.30 \\
        \bottomrule
    \end{tabular*}
    \vspace{-4mm}
\end{table}

\paragraph{LIBERO-Pro results.}
ACA achieves the shortest mean episode time among the six methods on LIBERO-Pro with $\pi_{0.5}$ (Table~\ref{tab:libero_pro}). It reduces mean time from 53.77\,s for Fixed-5 to 34.34\,s, yielding a $1.57\times$ speedup. ACA reaches 58.94\% success, 0.47$\%$ above Fixed-5 and 0.21$\%$ below AAC, which has the highest success rate.

\vspace{-4mm}
\paragraph{RoboCasa365 results.}
ACA achieves the lowest overall mean task time with $\pi_{0.5}$ on RoboCasa365 (Table~\ref{tab:robocasa}), reducing it from 130.26\,s for Fixed-5 to 99.96\,s, a $1.30\times$ speedup. ACA attains the highest Atomic Seen success rate at 62.22\% and the shortest Composite Unseen mean time at 157.39\,s. RTC leads in success on both composite splits and overall, and has the shortest mean time on Atomic Seen and Composite Seen. Overall, ACA reaches 27.20\% success compared with 22.00\% for Fixed-5 and 28.00\% for RTC.

\begin{table*}[!t]
    \centering
    \caption{Real-world performance with $\pi_{0.5}$ on an ARX X5 arm. Task entries give success rate (\%) / speedup ($\times$), followed by end-to-end task time (s) in parentheses. Average success and time weight the three tasks equally. Average speedup is the ratio of the baseline and method average task times.}
    \label{tab:realworld}
    \begin{tabular*}{\textwidth}{@{\extracolsep{\fill}}l@{}c@{}c@{}c@{}c@{}c@{}c@{}}
        \toprule
        & \multicolumn{3}{c}{Success / Speedup (Time)} & Avg. SR & Avg. E2E & Avg. speedup \\
        \cmidrule(lr){2-4}
        Method & Fruit-to-Pot & Cube-to-Cup & Stack Cups & (\%) $\uparrow$ & time (s) $\downarrow$ & ($\times$) $\uparrow$ \\
        \midrule
        $\pi_{0.5}$~\cite{pi05} & 72.00 / 1.00 (18.68) & 64.00 / 1.00 (32.72) & 60.00 / 1.00 (44.27) & 65.33 & 31.89 & 1.00 \\
        \addlinespace[2pt]
        \rowcolor{myblue!18} $\pi_{0.5}$~\cite{pi05} + ACA (Ours) & 80.00 / 1.52 (12.32) & 68.00 / 1.76 (18.58) & 66.00 / 1.65 (26.83) & 71.33 & 19.24 & 1.66 \\
        \bottomrule
    \end{tabular*}
    \vspace{-2mm}
\end{table*}

\begin{figure*}[!t]
    \centering
    \includegraphics[width=\textwidth]{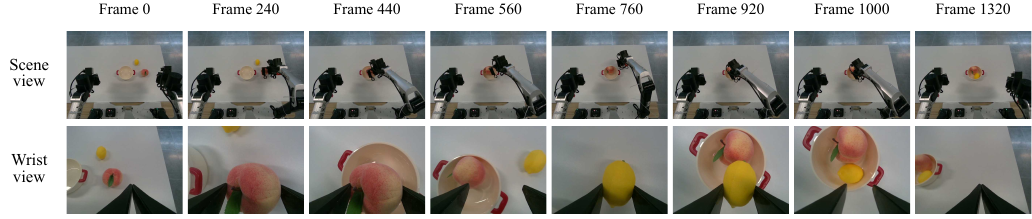}
    \caption{A complete successful ACA execution on Fruit-to-Pot. Eight selected moments run from left to right through the initial state, grasping, transferring, and placing each fruit, and the final state with both fruits in the pot and the arm withdrawn. Top and bottom rows show scene and wrist-camera views at matching stored frame indices.}
    \label{fig:realworld_main}
    \vspace{-3mm}
\end{figure*}


\paragraph{Ablation studies.}
\label{sec:ablation}
Table~\ref{tab:ablation} evaluates ACA and its ablations with $\pi_{0.5}$ on LIBERO~\cite{libero}. The variant \emph{w/o adaptive chunking} fixes the execution length at five actions. The variant \emph{w/o delay-aware scheduling} starts the next inference immediately at chunk onset ($b=0$). \emph{Naive Async} removes both modules and uses immediate inference with fixed five-action chunks. Full ACA achieves the highest success rate, 96.77\%, at 24.30\,s per episode. It exceeds the variants without delay-aware scheduling and without adaptive chunking by 0.90 and 1.98 percentage points, respectively. Their mean times are 24.15\,s and 24.22\,s. Naive Async gives the shortest time, 23.79\,s, with 94.42\% success. Full ACA gains 2.35 $\%$ in success with an additional 0.51\,s per episode, while retaining a $1.54\times$ speedup over synchronous Fixed-5.

\vspace{-2mm}
\paragraph{Boundary waiting.}
Figure~\ref{fig:boundary_wait} compares mean boundary-wait time across six methods. ACA achieves the lowest pooled wait of 0.268\,s per episode, substantially lower than Fixed-5 (13.366\,s) and RTC (4.593\,s). This corresponds to only 1.10\% of total task time, compared with 35.81\% for Fixed-5 and 16.31\% for RTC. Across individual suites, ACA achieves the lowest waiting time on Object, Goal, and Long, while RTC performs best on Spatial. These results show that ACA effectively reduces handover delays across different task suites.

\subsection{Real-World Results}
\label{sec:realworld}
ACA achieves higher success rates and shorter task times on all three real-world tasks (Table~\ref{tab:realworld}). Success gains over the $\pi_{0.5}$ baseline range from 4.00 to 8.00 percentage points, with end-to-end task execution speedups of $1.52$--$1.76\times$. The largest speedup occurs on Cube-to-Cup, where task time decreases from 32.72\,s to 18.58\,s. We compute each speedup from the baseline and ACA task times for the same task. Figure~\ref{fig:realworld_main} illustrates a complete successful ACA execution on Fruit-to-Pot, from the initial configuration through the sequential grasping and placement of both fruits into the pot. Additional examples appear in Appendix.

\vspace{-2mm}
\section{Conclusion}
\label{sec:conclusion}
\vspace{-2mm}
We presented \textbf{ACA}, a training-free execution framework for frozen VLA policies. Tail activity from one Flow Matching trajectory determines the longest prefix within a cumulative risk budget, and recent latency samples determine the next inference start time. A fixed handover boundary connects these sequential decisions, with explicit rules for buffering, waiting, suffix alignment, and replanning. On LIBERO, ACA achieves $1.54\times$ and $1.36\times$ speedups over the $\pi_{0.5}$ and GR00T N1.7 references, respectively. With $\pi_{0.5}$ on LIBERO-Pro, it achieves 58.94\% success in 34.34\,s per episode, yielding a $1.57\times$ speedup over Fixed-5. ACA also achieves a $1.30\times$ speedup on RoboCasa365 and a $1.66\times$ speedup across three real-world tasks, where average success increases by 6 $\%$. These results support sequential execution-length selection and latency-aware scheduling as an effective approach to improving VLA execution efficiency in the evaluated settings as a \textit{free lunch}.
\vspace{-5mm}
\paragraph{Limitations.}
Dynamic environments remain challenging for reliable VLA execution, as unexpected environmental changes can invalidate ongoing predictions and disrupt asynchronous inference at runtime.

\clearpage
\section*{LLM Usage Statement}
During the preparation of this manuscript, we used OpenAI's GPT models solely for language polishing, specifically to improve grammar, readability, fluency, stylistic consistency, concision, and word choice. No LLMs were used to generate scientific ideas, research designs, experimental analyses, or core text. All LLM-assisted edits were thoroughly reviewed and revised by the authors, who take full responsibility for the content of this paper.

{
    \small
    \bibliographystyle{ieeenat_fullname}
    \bibliography{main}

@inproceedings{aac,
  author = {Yuanchang Liang and Xiaobo Wang and Kai Wang and Shuo Wang and Xiaojiang Peng and Haoyu Chen and David Kim Huat Chua and Prahlad Vadakkepat},
  title = {Adaptive Action Chunking at Inference-time for Vision-Language-Action Models},
  booktitle = {Proceedings of the IEEE/CVF Conference on Computer Vision and Pattern Recognition},
  year = {2026},
  pages = {20802--20811},
  url = {https://openaccess.thecvf.com/content/CVPR2026/papers/Liang_Adaptive_Action_Chunking_at_Inference-time_for_Vision-Language-Action_Models_CVPR_2026_paper.pdf}
}

@inproceedings{act,
  author = {Tony Z. Zhao and Vikash Kumar and Sergey Levine and Chelsea Finn},
  title = {Learning Fine-Grained Bimanual Manipulation with Low-Cost Hardware},
  booktitle = {Proceedings of Robotics: Science and Systems},
  year = {2023},
  doi = {10.15607/RSS.2023.XIX.016},
  url = {https://www.roboticsproceedings.org/rss19/p016.html}
}

@inproceedings{actiontoaction,
  author = {Jindou Jia and Gen Li and Xiangyu Chen and Tuo An and Yuxuan Hu and Jingliang Li and Xinying Guo and Jianfei Yang},
  title = {Action-to-Action Flow Matching},
  booktitle = {Proceedings of Robotics: Science and Systems},
  year = {2026},
  url = {https://www.roboticsproceedings.org/rss22/p209.html}
}

@inproceedings{arvla,
  author = {Yutong Hu and Jan-Nico Zaech and Nikolay Nikolov and Yuanqi Yao and Sombit Dey and Giuliano Albanese and Renaud Detry and Van Gool, Luc and Danda Pani Paudel},
  title = {{AR-VLA}: Autoregressive Action Expert for Vision--Language--Action Models},
  booktitle = {Proceedings of Robotics: Science and Systems},
  year = {2026},
  url = {https://www.roboticsproceedings.org/rss22/p085.html}
}

@inproceedings{autohorizon,
  author = {Haoxuan Wang and Gengyu Zhang and Yan Yan and Ramana Rao Kompella and Gaowen Liu},
  title = {{VLA} Knows its Limits: Adaptive Execution Horizons for Robot Policies},
  booktitle = {Computer Vision -- ECCV 2026},
  year = {2026},
  series = {Lecture Notes in Computer Science},
  volume = {17064},
  pages = {607--623},
  publisher = {Springer Nature Switzerland},
  doi = {10.1007/978-3-032-37196-6_33},
  url = {https://link.springer.com/chapter/10.1007/978-3-032-37196-6_33}
}

@inproceedings{bagelvla,
  author = {Yucheng Hu and Jianke Zhang and Yuanfei Luo and Yanjiang Guo and Xiaoyu Chen and Xinshu Sun and Kun Feng and Qingzhou Lu and Sheng Chen and Yangang Zhang and Wei Li and Jianyu Chen},
  title = {{BagelVLA}: Enhancing Long-Horizon Manipulation via Interleaved Vision-Language-Action Generation},
  booktitle = {Proceedings of Robotics: Science and Systems},
  year = {2026},
  url = {https://www.roboticsproceedings.org/rss22/p083.html}
}

@article{chunktrust,
  author = {Fanding Huang and Jingyan Jiang and Shifeng Bao and Mingkang Pu and Shiwei Li and Jing Xu and Shijia Xu and Guanbo Huang and Chenghao Gu and Yuzhi Huang and Chenxin Li and Faisal Nadeem Khan and Huan Yang and Yan Wang and Cheng Chi and Zhi Wang},
  title = {{ChunkTrust}: Adapting Execution Horizons for Robot Policies with Action-Expert Evidence},
  journal = {arXiv preprint arXiv:2609.39754},
  year = {2026},
  eprint = {2609.39754},
  archivePrefix = {arXiv},
  url = {https://arxiv.org/abs/2609.39754v2}
}

@inproceedings{clockwork,
  author = {Arpan Gujarati and Reza Karimi and Safya Alzayat and Wei Hao and Antoine Kaufmann and Ymir Vigfusson and Jonathan Mace},
  title = {Serving {DNNs} like Clockwork: Performance Predictability from the Bottom Up},
  booktitle = {14th USENIX Symposium on Operating Systems Design and Implementation},
  year = {2020},
  pages = {443--462},
  url = {https://www.usenix.org/conference/osdi20/presentation/gujarati}
}

@inproceedings{consistencypolicy,
  title = {Consistency Policy: Accelerated Visuomotor Policies via Consistency Distillation},
  author = {Aaditya Prasad and Kevin Lin and Jimmy Wu and Linqi Zhou and Jeannette Bohg},
  booktitle = {Robotics: Science and Systems},
  year = {2024},
  doi = {10.15607/RSS.2024.XX.071},
  url = {https://www.roboticsproceedings.org/rss20/p071.pdf}
}

@inproceedings{diffusionforcing,
  title = {Diffusion Forcing: Next-token Prediction Meets Full-Sequence Diffusion},
  author = {Boyuan Chen and Mart{\'i} Mons{\'o}, Diego and Yilun Du and Max Simchowitz and Russ Tedrake and Vincent Sitzmann},
  booktitle = {Advances in Neural Information Processing Systems},
  year = {2024},
  doi = {10.52202/079017-0759},
  url = {https://proceedings.neurips.cc/paper_files/paper/2024/hash/2aee1c4159e48407d68fe16ae8e6e49e-Abstract-Conference.html}
}

@inproceedings{diffusionpolicy,
  title = {Diffusion Policy: Visuomotor Policy Learning via Action Diffusion},
  author = {Cheng Chi and Siyuan Feng and Yilun Du and Zhenjia Xu and Eric Cousineau and Benjamin Burchfiel and Shuran Song},
  booktitle = {Robotics: Science and Systems},
  year = {2023},
  doi = {10.15607/RSS.2023.XIX.026},
  url = {https://www.roboticsproceedings.org/rss19/p026.pdf}
}

@article{dvac,
  author = {Xiangdong Feng and Yuxuan Cheng and Chen Shi and Boyao Han and Yuxuan Yan and Yitong Hong and Zhuotao Tian and Li Jiang},
  title = {Denoising Tells When to Replan: Denoising-Variance Adaptive Chunking for Flow-Based Robot Policies},
  journal = {arXiv preprint arXiv:2606.03847},
  year = {2026},
  eprint = {2606.03847},
  archivePrefix = {arXiv},
  url = {https://arxiv.org/abs/2606.03847}
}

@inproceedings{flowmatching,
  title = {Flow Matching for Generative Modeling},
  author = {Yaron Lipman and Ricky T. Q. Chen and Heli Ben-Hamu and Maximilian Nickel and Matt Le},
  booktitle = {International Conference on Learning Representations},
  year = {2023},
  url = {https://openreview.net/pdf?id=PqvMRDCJT9t}
}

@inproceedings{flowpolicy,
  title = {{FlowPolicy}: Enabling Fast and Robust {3D} Flow-Based Policy via Consistency Flow Matching for Robot Manipulation},
  author = {Qinglun Zhang and Zhen Liu and Haoqiang Fan and Guanghui Liu and Bing Zeng and Shuaicheng Liu},
  booktitle = {Proceedings of the AAAI Conference on Artificial Intelligence},
  year = {2025},
  pages = {14754--14762},
  doi = {10.1609/aaai.v39i14.33617},
  url = {https://ojs.aaai.org/index.php/AAAI/article/view/33617}
}

@article{freebar,
  author = {Wenbo Yu and Jifan Li and Wenke Xia and Yuchen Li and Yizhuo Zhang and Pei Ren and Zhengping Che and Di Hu},
  title = {Barrier-Constrained Guidance For Real-time Asynchronous {VLA} Execution},
  journal = {arXiv preprint arXiv:2610.14997},
  year = {2026},
  eprint = {2610.14997},
  archivePrefix = {arXiv},
  url = {https://arxiv.org/abs/2610.14997}
}

@article{futurertc,
  author = {Hai Jiang and Yixian Zou and Binbin Liang and Boqian Liu and Fanman Meng and Shuaicheng Liu},
  title = {{FutureRTC}: Real-Time Robot Execution with Anticipatory-Conditioned Action Chunking},
  journal = {arXiv preprint arXiv:2607.24008},
  year = {2026},
  eprint = {2607.24008},
  archivePrefix = {arXiv},
  url = {https://arxiv.org/abs/2607.24008}
}

@article{geoaac,
  author = {Xin Chen and Sen Chen and Yujuan Ding and Jian Liu and Guoqing Wang and Wei Ye and Heng Tao Shen and Yi Bin},
  title = {{GeoAAC}: Geometry-Based Adaptive Action Chunking from Denoising Trajectories in {VLA} Policies},
  journal = {arXiv preprint arXiv:2609.20776},
  year = {2026},
  eprint = {2609.20776},
  archivePrefix = {arXiv},
  url = {https://arxiv.org/abs/2609.20776}
}

@inproceedings{highfreqchunks,
  author = {Kunyun Wang and Yuhang Zheng and Yupeng Zheng and Jieru Zhao and Wenchao Ding},
  title = {Learning High-Frequency Continuous Action Chunks in Latent Space},
  booktitle = {Proceedings of the 43rd International Conference on Machine Learning},
  year = {2026},
  pages = {132798--132814},
  url = {https://proceedings.mlr.press/v306/wang26lj.html}
}

@inproceedings{interact,
  author = {Andrew Choong-Won Lee and Ian Chuang and Ling-Yuan Chen and Iman Soltani},
  title = {{InterACT}: Inter-dependency Aware Action Chunking with Hierarchical Attention Transformers for Bimanual Manipulation},
  booktitle = {Proceedings of the 8th Conference on Robot Learning},
  year = {2025},
  pages = {1730--1743},
  url = {https://proceedings.mlr.press/v270/lee25a.html}
}

@article{knowingstop,
  author = {Runze Xu and Xiaolong Shan and Shuang Dai and Yu Wang and Jincheng Yu},
  title = {Knowing When to Stop: Adaptive Action Chunking via Internal Cross-Attention Dynamics in {VLAs}},
  journal = {arXiv preprint arXiv:2609.00908},
  year = {2026},
  eprint = {2609.00908},
  archivePrefix = {arXiv},
  url = {https://arxiv.org/abs/2609.00908v3}
}

@inproceedings{libero,
  author = {Bo Liu and Yifeng Zhu and Chongkai Gao and Yihao Feng and Qiang Liu and Yuke Zhu and Peter Stone},
  title = {{LIBERO}: Benchmarking Knowledge Transfer for Lifelong Robot Learning},
  booktitle = {Advances in Neural Information Processing Systems},
  year = {2023},
  url = {https://papers.nips.cc/paper_files/paper/2023/hash/8c3c666820ea055a77726d66fc7d447f-Abstract-Datasets_and_Benchmarks.html}
}

@inproceedings{liberoplus,
  author = {Senyu Fei and Siyin Wang and Junhao Shi and Zihao Dai and Jikun Cai and Pengfang Qian and Li Ji and Xinzhe He and Shiduo Zhang and Zhaoye Fei and Jinlan Fu and Jingjing Gong and Xipeng Qiu},
  title = {{LIBERO-Plus}: A Progressive Robustness Benchmark for Visual-Language-Action Models},
  booktitle = {Proceedings of the IEEE/CVF Conference on Computer Vision and Pattern Recognition},
  year = {2026},
  pages = {38574--38583},
  url = {https://openaccess.thecvf.com/content/CVPR2026/html/Fei_LIBERO-Plus_A_Progressive_Robustness_Benchmark_for_Visual-Language-Action_Models_CVPR_2026_paper.html}
}

@article{liulayland,
  author = {C. L. Liu and James W. Layland},
  title = {Scheduling Algorithms for Multiprogramming in a Hard-Real-Time Environment},
  journal = {Journal of the ACM},
  year = {1973},
  volume = {20},
  number = {1},
  pages = {46--61},
  doi = {10.1145/321738.321743},
  url = {https://www.sigmod.org/publications/dblp/db/journals/jacm/LiuL73.html}
}

@inproceedings{moh,
  author = {Dong Jing and Gang Wang and Jiaqi Liu and Weiliang Tang and Zelong Sun and Yunchao Yao and Zhenyu Wei and Yunhui Liu and Zhiwu Lu and Mingyu Ding},
  title = {Mixture of Horizons in Action Chunking},
  booktitle = {Proceedings of the 43rd International Conference on Machine Learning},
  year = {2026},
  pages = {54350--54370},
  url = {https://proceedings.mlr.press/v306/jing26f.html}
}

@inproceedings{omp,
  title = {{OMP}: One-step {Meanflow} Policy with Directional Alignment},
  author = {Han Fang and Yize Huang and Yuheng Zhao and Paul Weng and Xiao Li and Yutong Ban},
  booktitle = {International Conference on Machine Learning},
  year = {2026},
  pages = {29147--29166},
  url = {https://proceedings.mlr.press/v306/fang26h.html}
}

@inproceedings{onedp,
  title = {One-Step Diffusion Policy: Fast Visuomotor Policies via Diffusion Distillation},
  author = {Zhendong Wang and Max Li and Ajay Mandlekar and Zhenjia Xu and Jiaojiao Fan and Yashraj Narang and Linxi Fan and Yuke Zhu and Yogesh Balaji and Mingyuan Zhou and Ming-Yu Liu and Yu Zeng},
  booktitle = {International Conference on Machine Learning},
  year = {2025},
  pages = {63399--63416},
  url = {https://proceedings.mlr.press/v267/wang25ba.html}
}

@inproceedings{optimusvla,
  author = {Zaijing Li and Bing Hu and Rui Shao and Gongwei Chen and Dongmei Jiang and Pengwei Xie and Jianye Hao and Liqiang Nie},
  title = {Global Prior Meets Local Consistency: Dual-Memory Augmented Vision-Language-Action Model for Efficient Robotic Manipulation},
  booktitle = {Proceedings of the IEEE/CVF Conference on Computer Vision and Pattern Recognition},
  year = {2026},
  pages = {35135--35145},
  url = {https://openaccess.thecvf.com/content/CVPR2026/html/Li_Global_Prior_Meets_Local_Consistency_Dual-Memory_Augmented_Vision-Language-Action_Model_for_CVPR_2026_paper.html}
}

@article{pace,
  author = {Junnan Nie and Jiayi Li and Chenghao Liu and Junyi Lao and Jiachen Zhang and Tianle Zhang and Songfang Huang},
  title = {{PACE}: Phase-Aware Chunk Execution for Robot Policies with Action Chunking},
  journal = {arXiv preprint arXiv:2606.00537},
  year = {2026},
  eprint = {2606.00537},
  archivePrefix = {arXiv},
  url = {https://arxiv.org/abs/2606.00537v4}
}

@inproceedings{pi05,
  author = {Black, Kevin and Brown, Noah and Darpinian, James and Dhabalia, Karan and Driess, Danny and Esmail, Adnan and Equi, Michael Robert and Finn, Chelsea and Fusai, Niccolo and Galliker, Manuel Y. and Ghosh, Dibya and Groom, Lachy and Hausman, Karol and ichter, brian and Jakubczak, Szymon and Jones, Tim and Ke, Liyiming and LeBlanc, Devin and Levine, Sergey and Li-Bell, Adrian and Mothukuri, Mohith and Nair, Suraj and Pertsch, Karl and Ren, Allen Z. and Shi, Lucy Xiaoyang and Smith, Laura and Springenberg, Jost Tobias and Stachowicz, Kyle and Tanner, James and Vuong, Quan and Walke, Homer and Walling, Anna and Wang, Haohuan and Yu, Lili and Zhilinsky, Ury},
  title = {{$\pi_{0.5}$}: a Vision-Language-Action Model with Open-World Generalization},
  booktitle = {Proceedings of The 9th Conference on Robot Learning},
  year = {2025},
  pages = {17--40},
  volume = {305},
  series = {Proceedings of Machine Learning Research},
  publisher = {PMLR},
  url = {https://proceedings.mlr.press/v305/black25a.html}
}

@article{react,
  author = {Yansong Wu and Huaqing Li and Tianding Hou and Lingyun Chen and Alois Knoll},
  title = {React When You Need To: Event-Triggered Asynchronous Inference for {VLA} Policies},
  journal = {arXiv preprint arXiv:2609.22587},
  year = {2026},
  eprint = {2609.22587},
  archivePrefix = {arXiv},
  url = {https://arxiv.org/abs/2609.22587}
}

@article{regressionquantiles,
  author = {Roger Koenker and Bassett, Jr., Gilbert},
  title = {Regression Quantiles},
  journal = {Econometrica},
  year = {1978},
  volume = {46},
  number = {1},
  pages = {33--50},
  doi = {10.2307/1913643},
  url = {https://www.jstor.org/stable/1913643}
}

@inproceedings{rtc,
  author = {Kevin Black and Manuel Y. Galliker and Sergey Levine},
  title = {Real-Time Execution of Action Chunking Flow Policies},
  booktitle = {Advances in Neural Information Processing Systems},
  year = {2025},
  volume = {38},
  pages = {37596--37620},
  doi = {10.52202/085713-1122},
  url = {https://papers.nips.cc/paper_files/paper/2025/hash/300ccb2187dedd4edcc07f7e76d8e553-Abstract-Conference.html}
}

@inproceedings{sparseactiondiffusion,
  title = {Test-time Sparsity for Extreme Fast Action Diffusion},
  author = {Kangye Ji and Yuan Meng and Jianbo Zhou and Ye Li and Chen Tang and Zhi Wang},
  booktitle = {Proceedings of the IEEE/CVF Conference on Computer Vision and Pattern Recognition},
  year = {2026},
  pages = {9414--9423},
  url = {https://openaccess.thecvf.com/content/CVPR2026/html/Ji_Test-time_Sparsity_for_Extreme_Fast_Action_Diffusion_CVPR_2026_paper.html}
}

@inproceedings{streamingdiffusion,
  title = {Fast Policy Synthesis with Variable Noise Diffusion Models},
  author = {Sigmund Hennum H{\o}eg and Yilun Du and Olav Egeland},
  booktitle = {IEEE International Conference on Robotics and Automation},
  year = {2025},
  doi = {10.1109/ICRA55743.2025.11127858},
  url = {https://ieeexplore.ieee.org/document/11127858}
}

@inproceedings{streamingflow,
  title = {Streaming Flow Policy: Simplifying diffusion/flow-matching policies by treating action trajectories as flow trajectories},
  author = {Sunshine Jiang and Xiaolin Fang and Nicholas Roy and Tom{\'a}s Lozano-P{\'e}rez and Leslie Pack Kaelbling and Siddharth Ancha},
  booktitle = {Conference on Robot Learning},
  year = {2025},
  pages = {238--257},
  url = {https://proceedings.mlr.press/v305/jiang25a.html}
}

@inproceedings{survey_avavla,
  author = {Xiao, Lei and Li, Jifeng and Gao, Juntao and Ye, Feiyang and Jin, Yan and Qian, Jingjing and Zhang, Jing and Wu, Yong and Yu, Xiaoyuan},
  title = {{AVA-VLA}: Improving Vision-Language-Action models with Active Visual Attention},
  booktitle = {Proceedings of the IEEE/CVF Conference on Computer Vision and Pattern Recognition (CVPR)},
  year = {2026},
  pages = {13453--13463},
  url = {https://openaccess.thecvf.com/content/CVPR2026/html/Xiao_AVA-VLA_Improving_Vision-Language-Action_models_with_Active_Visual_Attention_CVPR_2026_paper.html}
}

@article{survey_baker,
  author = {Kenneth R. Baker and Gary D. Scudder},
  title = {Sequencing with Earliness and Tardiness Penalties: A Review},
  journal = {Operations Research},
  year = {1990},
  volume = {38},
  number = {1},
  pages = {22--36},
  doi = {10.1287/opre.38.1.22},
  url = {https://pubsonline.informs.org/doi/10.1287/opre.38.1.22}
}

@inproceedings{survey_bid,
  author = {Yuejiang Liu and Jubayer Ibn Hamid and Annie Xie and Yoonho Lee and Maximilian Du and Chelsea Finn},
  title = {Bidirectional Decoding: Improving Action Chunking via Guided Test-Time Sampling},
  booktitle = {International Conference on Learning Representations},
  year = {2025},
  url = {https://proceedings.iclr.cc/paper_files/paper/2025/hash/0d78dd998f7b9ac79604d47a2d79bb0d-Abstract-Conference.html}
}

@inproceedings{survey_cotvla,
  author = {Zhao, Qingqing and Lu, Yao and Kim, Moo Jin and Fu, Zipeng and Zhang, Zhuoyang and Wu, Yecheng and Li, Zhaoshuo and Ma, Qianli and Han, Song and Finn, Chelsea and Handa, Ankur and Lin, Tsung-Yi and Wetzstein, Gordon and Liu, Ming-Yu and Xiang, Donglai},
  title = {{CoT-VLA}: Visual Chain-of-Thought Reasoning for Vision-Language-Action Models},
  booktitle = {Proceedings of the IEEE/CVF Conference on Computer Vision and Pattern Recognition (CVPR)},
  year = {2025},
  pages = {1702--1713},
  url = {https://openaccess.thecvf.com/content/CVPR2025/html/Zhao_CoT-VLA_Visual_Chain-of-Thought_Reasoning_for_Vision-Language-Action_Models_CVPR_2025_paper.html}
}

@inproceedings{survey_dexvla,
  author = {Wen, Junjie and Zhu, Yichen and Li, Jinming and Tang, Zhibin and Shen, Chaomin and Feng, Feifei},
  title = {{DexVLA}: Vision-Language Model with Plug-In Diffusion Expert for General Robot Control},
  booktitle = {Proceedings of The 9th Conference on Robot Learning},
  year = {2025},
  pages = {3094--3114},
  volume = {305},
  series = {Proceedings of Machine Learning Research},
  publisher = {PMLR},
  url = {https://proceedings.mlr.press/v305/wen25b.html}
}

@inproceedings{survey_ecovla,
  author = {Huang, Yuting and Ding, Leilei and Tang, Zhipeng and Zhu, Zenghuan and Deng, Jiajun and Lin, Xinrui and Liu, Shuo and Ren, Haojie and Ji, Jianmin and Zhang, Yanyong},
  title = {{EcoVLA}: Environment-Aware Adaptive Pruning with Interleaved Inference Orchestration for Vision-Language-Action Models},
  booktitle = {Proceedings of the 43rd International Conference on Machine Learning},
  year = {2026},
  pages = {46521--46534},
  volume = {306},
  series = {Proceedings of Machine Learning Research},
  publisher = {PMLR},
  url = {https://proceedings.mlr.press/v306/huang26h.html}
}

@inproceedings{survey_efficientvla,
  author = {Yang, Yantai and Wang, Yuhao and Wen, Zichen and Luo, Zhongwei and Zou, Chang and Zhang, Zhipeng and Wen, Chuan and Zhang, Linfeng},
  title = {{EfficientVLA}: Training-Free Acceleration and Compression for Vision-Language-Action Models},
  booktitle = {Advances in Neural Information Processing Systems},
  year = {2025},
  volume = {38},
  doi = {10.52202/085713-1365},
  url = {https://proceedings.neurips.cc/paper_files/paper/2025/hash/3a2ef31a1e45908901adc0ca853a8faf-Abstract-Conference.html}
}

@inproceedings{survey_evo1,
  author = {Lin, Tao and Zhong, Yilei and Du, Yuxin and Zhang, Jingjing and Liu, Jiting and Chen, Yinxinyu and Gu, Encheng and Liu, Ziyan and Cai, Hongyi and Zou, Yanwen and Zou, Lixing and Zhou, Zhaoye and Li, Gen and Zhao, Bo},
  title = {{Evo-1}: Lightweight Vision-Language-Action Model with Preserved Semantic Alignment},
  booktitle = {Proceedings of the IEEE/CVF Conference on Computer Vision and Pattern Recognition (CVPR)},
  year = {2026},
  pages = {13397--13406},
  url = {https://openaccess.thecvf.com/content/CVPR2026/html/Lin_Evo-1_Lightweight_Vision-Language-Action_Model_with_Preserved_Semantic_Alignment_CVPR_2026_paper.html}
}

@inproceedings{survey_fast_tokenizer,
  author = {Pertsch, Karl and Stachowicz, Kyle and Ichter, Brian and Driess, Danny and Nair, Suraj and Vuong, Quan and Mees, Oier and Finn, Chelsea and Levine, Sergey},
  title = {{FAST}: Efficient Action Tokenization for Vision-Language-Action Models},
  booktitle = {Proceedings of Robotics: Science and Systems},
  year = {2025},
  doi = {10.15607/RSS.2025.XXI.012},
  url = {https://roboticsproceedings.org/rss21/p012.html}
}

@inproceedings{survey_fastthinkact,
  author = {Huang, Chi-Pin and Man, Yunze and Yu, Zhiding and Chen, Min-Hung and Kautz, Jan and Wang, Yu-Chiang Frank and Yang, Fu-En},
  title = {{Fast-ThinkAct}: Efficient Vision-Language-Action Reasoning via Verbalizable Latent Planning},
  booktitle = {Proceedings of the IEEE/CVF Conference on Computer Vision and Pattern Recognition (CVPR)},
  year = {2026},
  pages = {5070--5081},
  url = {https://openaccess.thecvf.com/content/CVPR2026/html/Huang_Fast-ThinkAct_Efficient_Vision-Language-Action_Reasoning_via_Verbalizable_Latent_Planning_CVPR_2026_paper.html}
}

@inproceedings{survey_flower,
  author = {Reuss, Moritz and Zhou, Hongyi and R\"{u}hle, Marcel and Ya\u{g}murlu, \"{O}mer Erdin\c{c} and Otto, Fabian and Lioutikov, Rudolf},
  title = {{FLOWER}: Democratizing Generalist Robot Policies with Efficient Vision-Language-Flow Models},
  booktitle = {Proceedings of The 9th Conference on Robot Learning},
  year = {2025},
  pages = {3736--3761},
  volume = {305},
  series = {Proceedings of Machine Learning Research},
  publisher = {PMLR},
  url = {https://proceedings.mlr.press/v305/reuss25a.html}
}

@inproceedings{survey_legato,
  author = {Yufeng Liu and Hang Yu and Juntu Zhao and Bocheng Li and Di Zhang and Mingzhu Li and Wenxuan Wu and Yingdong Hu and Junyuan Xie and Junliang Guo and Dequan Wang and Yang Gao},
  title = {Learning Native Continuation for Action Chunking Flow Policies},
  booktitle = {Proceedings of Robotics: Science and Systems},
  year = {2026},
  doi = {10.15607/RSS.2026.XXII.058},
  url = {https://www.roboticsproceedings.org/rss22/p058.html}
}

@inproceedings{survey_openvla,
  author = {Kim, Moo Jin and Pertsch, Karl and Karamcheti, Siddharth and Xiao, Ted and Balakrishna, Ashwin and Nair, Suraj and Rafailov, Rafael and Foster, Ethan P and Sanketi, Pannag R and Vuong, Quan and Kollar, Thomas and Burchfiel, Benjamin and Tedrake, Russ and Sadigh, Dorsa and Levine, Sergey and Liang, Percy and Finn, Chelsea},
  title = {{OpenVLA}: An Open-Source Vision-Language-Action Model},
  booktitle = {Proceedings of The 8th Conference on Robot Learning},
  year = {2025},
  pages = {2679--2713},
  volume = {270},
  series = {Proceedings of Machine Learning Research},
  publisher = {PMLR},
  url = {https://proceedings.mlr.press/v270/kim25c.html}
}

@inproceedings{survey_openvla_oft,
  author = {Kim, Moo Jin and Finn, Chelsea and Liang, Percy},
  title = {Fine-Tuning Vision-Language-Action Models: Optimizing Speed and Success},
  booktitle = {Proceedings of Robotics: Science and Systems},
  year = {2025},
  doi = {10.15607/RSS.2025.XXI.017},
  url = {https://www.roboticsproceedings.org/rss21/p017.html}
}

@inproceedings{survey_pi0,
  author = {Black, Kevin and Brown, Noah and Driess, Danny and Esmail, Adnan and Equi, Michael Robert and Finn, Chelsea and Fusai, Niccolo and Groom, Lachy and Hausman, Karol and Ichter, Brian and Jakubczak, Szymon and Jones, Tim and Ke, Liyiming and Levine, Sergey and Li-Bell, Adrian and Mothukuri, Mohith and Nair, Suraj and Pertsch, Karl and Shi, Lucy Xiaoyang and Smith, Laura and Tanner, James and Vuong, Quan and Walling, Anna and Wang, Haohuan and Zhilinsky, Ury},
  title = {{$\pi_{0}$}: A Vision-Language-Action Flow Model for General Robot Control},
  booktitle = {Proceedings of Robotics: Science and Systems},
  year = {2025},
  doi = {10.15607/RSS.2025.XXI.010},
  url = {https://roboticsproceedings.org/rss21/p010.html}
}

@inproceedings{survey_quantvla,
  author = {Zhang, Jingxuan and Hsieh, Yunta and Wan, Zhongwei and Lin, Haokun and Wang, Xin and Wang, Ziqi and Lei, Yingtie and Zhang, Mi},
  title = {{QuantVLA}: Scale-Calibrated Post-Training Quantization for Vision-Language-Action Models},
  booktitle = {Proceedings of the IEEE/CVF Conference on Computer Vision and Pattern Recognition (CVPR)},
  year = {2026},
  pages = {39539--39549},
  url = {https://openaccess.thecvf.com/content/CVPR2026/html/Zhang_QuantVLA_Scale-Calibrated_Post-Training_Quantization_for_Vision-Language-Action_Models_CVPR_2026_paper.html}
}

@inproceedings{survey_reflex_vla,
  author = {Guo, Yuanchun and Liu, Bingyan},
  title = {{Reflex}: Real-Time Vision-Language-Action Control through Streaming Inference},
  booktitle = {Proceedings of the 43rd International Conference on Machine Learning},
  year = {2026},
  pages = {38093--38108},
  volume = {306},
  series = {Proceedings of Machine Learning Research},
  publisher = {PMLR},
  url = {https://proceedings.mlr.press/v306/guo26l.html}
}

@inproceedings{survey_univla,
  author = {Bu, Qingwen and Yang, Yanting and Cai, Jisong and Gao, Shenyuan and Ren, Guanghui and Yao, Maoqing and Luo, Ping and Li, Hongyang},
  title = {Learning to Act Anywhere with Task-centric Latent Actions},
  booktitle = {Proceedings of Robotics: Science and Systems},
  year = {2025},
  doi = {10.15607/RSS.2025.XXI.014},
  url = {https://roboticsproceedings.org/rss21/p014.html}
}

@inproceedings{survey_vla_cache,
  author = {Xu, Siyu and Wang, Yunke and Xia, Chenghao and Zhu, Dihao and Huang, Tao and Xu, Chang},
  title = {{VLA-Cache}: Efficient Vision-Language-Action Manipulation via Adaptive Token Caching},
  booktitle = {Advances in Neural Information Processing Systems},
  year = {2025},
  volume = {38},
  doi = {10.52202/085713-5484},
  url = {https://proceedings.neurips.cc/paper_files/paper/2025/hash/f062da1973ac9ac61fc6d44dd7fa309f-Abstract-Conference.html}
}

@inproceedings{survey_vqvla,
  author = {Wang, Yating and Zhu, Haoyi and Liu, Mingyu and Yang, Jiange and Fang, Hao-Shu and He, Tong},
  title = {{VQ-VLA}: Improving Vision-Language-Action Models via Scaling Vector-Quantized Action Tokenizers},
  booktitle = {Proceedings of the IEEE/CVF International Conference on Computer Vision (ICCV)},
  year = {2025},
  pages = {11089--11099},
  url = {https://openaccess.thecvf.com/content/ICCV2025/html/Wang_VQ-VLA_Improving_Vision-Language-Action_Models_via_Scaling_Vector-Quantized_Action_Tokenizers_ICCV_2025_paper.html}
}
}

\clearpage
\setcounter{page}{1}
\maketitlesupplementary

\appendix
\section{Runtime Execution and Implementation}
\label{app:runtime}

\subsection{Asynchronous Execution and Handover}
\label{app:handover}
Just before action $b_n^*$ of chunk $n$ (zero-based), the executor copies the current observation and robot state, tags the snapshot with a request identifier and the execution index $q_n$, and submits it to the background worker. At most one asynchronous request is in flight.

Let $t_n^{\mathrm{end}}$ be the completion time of the last action in the selected prefix, and let $t_{n+1}^{\mathrm{ready}}$ be the time when the next request's decoded actions and activity vector are both available. At a nonterminal boundary, the earliest time at which the executor can check the next prediction is
\begin{equation}
    t_{n+1}^{\mathrm{handover}}=
    \max(t_n^{\mathrm{end}},t_{n+1}^{\mathrm{ready}}).
    \label{eq:handover}
\end{equation}
At handover the executor aligns the suffix and checks its feasibility before issuing the next action.

\paragraph{Tail-state capture.}
The $\pi_{0.5}$ implementation retains $M_{\mathrm{tail}}+1$ consecutive normalized states to compute the $M_{\mathrm{tail}}$ adjacent differences in Eq.~\eqref{eq:update}. With $M=10$ and $M_{\mathrm{tail}}=3$, these are $Z_j^{(7)},\ldots,Z_j^{(10)}$, each restricted to the $10\times7$ evaluated action coordinates. The original decoder consumes the final model state. In a same-noise preflight check, the instrumented and original samplers produced identical decoded actions, and the retained states matched the corresponding suffix of the full trace.

\subsection{Non-preemptive Execution and Prediction Buffering}
\label{app:nonpreemptive}
An early result stays buffered until the selected prefix ends. A late result makes the executor wait at that boundary without issuing another simulator step in unpaced LIBERO. At an ordinary handover,

\begin{align}
    s_{n+1}&=c_n=s_n+K_n,
    \label{eq:next-index}\\
    u_{j_{n+1}}&=q_n=s_n+b_n^*.
    \label{eq:next-anchor}
\end{align}
Consequently, the expired prefix of the next prediction is
\begin{equation}
    \ell_{n+1}=s_{n+1}-u_{j_{n+1}}=K_n-b_n^*.
    \label{eq:trim}
\end{equation}
Equation~\eqref{eq:trim} counts completed actions since observation capture. Waiting increases observation age in seconds while leaving the trim count fixed. Physical state mismatch still depends on the intervening motion and environment changes.

In LIBERO, success or the action limit can end the episode before the selected prefix is exhausted. If a request is already in flight, the runtime drains it for logging and discards the result after the timed episode ends.

\subsection{Risk-aware Replanning}
\label{app:replan}
An expired prediction ($\ell_n\geq H$) or an empty feasible set triggers a synchronous request at the current execution index. Each retry takes a snapshot of the current observation and robot state without advancing the execution index. Each fresh prediction starts at $\ell=0$ and is checked against the same budget $B$. The executor adopts the first prediction that passes and selects its longest feasible prefix. The retry counter resets at each chunk-selection event. If all $R_{\max}$ retries fail, the executor reports a planning failure.

\section{Timing-cost Interpretation}
\label{app:quantile}
For the continuous relaxation in Eq.~\eqref{eq:quantile}, assume the request latency $D$ has finite mean and its distribution $F_D$ is independent of the launch offset. The expected timing cost is convex in the overlap $w$. At a minimizer its one-sided slopes bracket zero, giving $F_D(w^-)\leq\alpha\leq F_D(w)$ with $\alpha=\lambda_{\mathrm{late}}/(\lambda_{\mathrm{late}}+\lambda_{\mathrm{early}})$. Thus the generalized quantile $F_D^{-1}(\alpha)$ minimizes the relaxed cost, including for repeated latency samples. The runtime evaluates the empirical cost at the legal integer offsets and takes the earliest minimizer.

\paragraph{Worked handover example.}
Consider $H=10$, an active prediction anchored at index 10, and a chunk starting at $s_n=12$. Trimming two positions leaves eight usable actions. If the first six aligned activities are $(0.10,0.15,0.10,0.20,0.20,0.10)$, then $R_n(5)=0.75$ and $R_n(6)=0.85$. With legal lengths $1$ through $10$ and $B=0.80$, the longest feasible prefix has $K_n=5$.

For $\bar\tau_n=0.10$\,s and weights $(4,1)$, latency samples of $0.22$, $0.29$, $0.33$, and $0.36$\,s give the following costs.\par
\smallskip
{\centering
\begin{tabular}{@{}l@{\quad}ccccc@{}}
    \toprule
    Offset $b$ & $0$ & $\mathbf{1}$ & $2$ & $3$ & $4$ \\
    \midrule
    Cost (s) & $0.20$ & $\mathbf{0.10}$ & $0.1125$ & $0.40$ & $0.80$ \\
    \bottomrule
\end{tabular}\par}
\smallskip
\noindent
The minimum at $b_n^*=1$ gives request anchor $q_n=13$ and handover index $c_n=17$. If the four remaining actions take $0.40$\,s, a $0.36$\,s request is buffered for $0.04$\,s, whereas a $0.46$\,s request incurs a $0.06$\,s wait. In both cases, the executor trims four positions from the new prediction and checks the remaining suffix for feasibility.

\section{Parameter Calibration and Computational Complexity}
\label{app:calibration}

\subsection{Development-set Calibration}
For the $\pi_{0.5}$ LIBERO configuration, calibration uses three groups of cases. In each of the four suites, task 8 with initial state 40 is used to fit the scale and candidate budgets, tasks 0 and 4 with state 40 are used to select a configuration, and tasks 1, 5, and 9 with state 41 are used to validate the frozen choice. All use seed group 0.

\paragraph{Fitting scales and candidate budgets.}
We collect the fitting traces with Naive Async, using five-action chunks and immediate requests. We sample 16 adopted predictions at evenly spaced positions in each of the four fitting episodes, with request indices $\mathcal D_{\mathrm{fit}}$. All $H$ final normalized action positions of each retained trace contribute to a per-dimension population standard deviation:
\begin{equation}
    \sigma_d=\max\!\left(
    \operatorname{Std}_{j\in\mathcal D_{\mathrm{fit}},\,0\le k<H}
    z_{j,k,d}^{(M)},\ \sigma_{\min}\right),
    \label{eq:scale}
\end{equation}
where $\sigma_{\min}=10^{-3}$. The fitted scales in action-dimension order, rounded to six decimals, are
\[
\begin{aligned}
\boldsymbol\sigma=(&0.418897,\ 0.470160,\ 0.500268,\ 0.157048,\\
                  &0.277575,\ 0.230335,\ 0.998325).
\end{aligned}
\]
We then compute the activities for the same fitting traces using these scales, $\epsilon=10^{-8}$, and $M_{\mathrm{tail}}=3$. For each trace, $\ell_j$ is the logged difference between the execution index at adoption and the request anchor. With a reference length $K_{\mathrm{ref}}=5$, the candidate budgets are quantiles of the cumulative activity on the aligned prefix:
\begin{equation}
    r_j=\sum_{k=0}^{K_{\mathrm{ref}}-1}v_{j,\ell_j+k},
    \qquad H-\ell_j\geq K_{\mathrm{ref}}.
    \label{eq:development-risk}
\end{equation}
All 64 traces supplied an eligible prefix. For quantile level $\rho$, we compute
\begin{equation}
    B=Q_\rho\bigl((r_j)_{j\ \mathrm{eligible}}\bigr),
    \label{eq:budget}
\end{equation}
using linear interpolation between ordered sample values. This quantile sets an activity threshold for prefix selection. It has no probabilistic calibration to task failure.

\paragraph{Selection and validation.}
We evaluate nine pairings of $B$ and $\lambda_{\mathrm{late}}$ on the eight development cases (Table~\ref{tab:calibration-grid}). We fix $\lambda_{\mathrm{early}}=1$, $\mathcal K=\{1,\ldots,10\}$, $N_w=64$, and $R_{\max}=8$. Both Fixed-5 and Naive Async succeed on all eight cases. An eligible ACA setting must cover all eight cases, incur no risk aborts, and match the higher reference success count. Among eligible settings we minimize total task time, selecting $\rho=0.95$, $B=2.1659693678878833$, and $\lambda_{\mathrm{late}}=4$.

\begin{table}[t]
    \centering
    \caption{Total task time in seconds over the eight development cases for each calibration setting. Columns vary $\lambda_{\mathrm{late}}$ with $\lambda_{\mathrm{early}}=1$. All nine settings completed all eight tasks successfully. Bold indicates the frozen choice.}
    \label{tab:calibration-grid}
    \begin{tabular}{@{}ccrrr@{}}
        \toprule
        $\rho$ & $B$ & $0.25$ & $1$ & $4$ \\
        \midrule
        0.50 & 1.69689 & 187.031 & 184.932 & 184.795 \\
        0.80 & 2.03968 & 187.005 & 185.269 & 182.884 \\
        0.95 & 2.16597 & 187.564 & 181.871 & \textbf{181.149} \\
        \bottomrule
    \end{tabular}
\end{table}

On the twelve validation cases, frozen ACA and Fixed-5 each succeed on 12 cases, and Naive Async succeeds on 11. Total task times are 264.457, 412.775, and 298.653\,s, respectively. These cases are separate from fitting and selection. The full 6,000-episode benchmark in Sec.~\ref{sec:setup} includes the case IDs used for calibration, with the selected parameters held fixed for all episodes.

\subsection{Online Statistics}
Each LIBERO episode initializes the latency window from 20 common preflight measurements and then appends the synchronous bootstrap latency. The duration window starts with the measured durations of the ten settling steps. Both windows retain the 64 most recent samples. The bootstrap, completed replans, and results collected at nonterminal handovers contribute submission-to-readiness latencies. This interval includes copying and preparing the observation, dispatching the request, running the policy, and preparing the decoded actions and activity. Executed actions contribute the measured wall time of the simulator step, including observation retrieval. The scheduler computes the duration mean once per chunk, before selecting the request offset for asynchronous inference.

\subsection{Computational Complexity}
\label{app:complexity}
Computing tail activity for one request takes
\begin{equation}
    O(M_{\mathrm{tail}}H d_a).
    \label{eq:activity-complexity}
\end{equation}
Suffix prefix sums and legal-length selection require
\begin{equation}
    O(H+|\mathcal K|).
    \label{eq:risk-complexity}
\end{equation}
Enumerating all start offsets with at most $N_w$ latency samples takes
\begin{equation}
    O(N_w K_n).
    \label{eq:timing-complexity}
\end{equation}
These costs describe the additional computation per request and selection event. Storing the retained states uses $O((M_{\mathrm{tail}}+1)H d_a)$ extra space. The runtime keeps the active result and at most one pending result, with $O(N_w)$ space for the two statistics windows. Tail activity reuses the original policy's generation trace. Each synchronous retry in Appendix~\ref{app:replan} incurs a full policy call and repeats the feasibility check.

\section{Complete Algorithm Pseudocode}
\label{app:algorithm}
Algorithm~1 uses zero-based indices, and $p$ counts completed actions. For instruction $g$ and snapshot $X=(o,x)$ anchored at $u$, $\operatorname{Predict}(X,u)$ returns the request identifier, anchor, decoded actions, tail activities, and submission-to-readiness latency as $P=(\mathrm{id},u,A,v,D)$. The helper $\operatorname{Feasible}(P,p)$ returns $\ell=p-P.u$ and the feasible lengths from Eq.~\eqref{eq:feasible}, using prefix sums of $P.v[\ell:H]$. An expired suffix yields an empty set. The latency and duration windows each retain the latest $N_w$ samples.

\noindent\begin{minipage}{\linewidth}
\begin{tabular}{@{}r@{\hspace{0.5em}}p{\dimexpr\linewidth-2em\relax}@{}}
\toprule
\multicolumn{2}{@{}l@{}}{\textbf{Algorithm 1} ACA runtime} \\
\midrule
\multicolumn{2}{@{}p{\linewidth}@{}}{\textbf{Input:} Policy $\pi_\theta$, instruction $g$, parameters in Sec.~\ref{sec:method} and Appendix~\ref{app:calibration}, and initialized nonempty windows $\mathcal D,\mathcal T$.} \\
\multicolumn{2}{@{}p{\linewidth}@{}}{\textbf{Output:} Task execution result or planning failure.} \\
1: & $p\leftarrow0$ and capture snapshot $X$. \\
2: & $P\leftarrow\operatorname{Predict}(X,p)$. Append $P.D$ to $\mathcal D$. \\
3: & \textbf{while} the task has not terminated \textbf{do} \\
4: & \hspace*{0.8em}\parbox[t]{\dimexpr\linewidth-0.8em\relax}{$(\ell,\mathcal F)\leftarrow\operatorname{Feasible}(P,p)$; $r\leftarrow0$} \\
5: & \hspace*{0.8em}\parbox[t]{\dimexpr\linewidth-0.8em\relax}{\textbf{while} $\mathcal F=\varnothing$ \textbf{do}} \\
6: & \hspace*{1.6em}\parbox[t]{\dimexpr\linewidth-1.6em\relax}{\textbf{if} $r\geq R_{\max}$ \textbf{then return} planning failure} \\
7: & \hspace*{1.6em}\parbox[t]{\dimexpr\linewidth-1.6em\relax}{Refresh $X$. Set $P\leftarrow\operatorname{Predict}(X,p)$. Append $P.D$ to $\mathcal D$.} \\
8: & \hspace*{1.6em}\parbox[t]{\dimexpr\linewidth-1.6em\relax}{$(\ell,\mathcal F)\leftarrow\operatorname{Feasible}(P,p)$; $r\leftarrow r+1$} \\
9: & \hspace*{0.8em}\parbox[t]{\dimexpr\linewidth-0.8em\relax}{\textbf{end while}} \\
10: & \hspace*{0.8em}\parbox[t]{\dimexpr\linewidth-0.8em\relax}{$K\leftarrow\max\mathcal F$ \hfill (Eq.~\eqref{eq:length})} \\
11: & \hspace*{0.8em}\parbox[t]{\dimexpr\linewidth-0.8em\relax}{$\bar\tau\leftarrow\operatorname{mean}(\mathcal T)$} \\
12: & \hspace*{0.8em}\parbox[t]{\dimexpr\linewidth-0.8em\relax}{$b^*\leftarrow$ earliest minimizer in Eq.~\eqref{eq:offset}.} \\
13: & \hspace*{0.8em}\parbox[t]{\dimexpr\linewidth-0.8em\relax}{\textbf{for} $i=0,\ldots,K-1$ \textbf{do}} \\
14: & \hspace*{1.6em}\parbox[t]{\dimexpr\linewidth-1.6em\relax}{\textbf{if} $i=b^*$ \textbf{then}} \\
15: & \hspace*{2.4em}\parbox[t]{\dimexpr\linewidth-2.4em\relax}{Capture snapshot $X$ at anchor $p$.} \\
16: & \hspace*{2.4em}\parbox[t]{\dimexpr\linewidth-2.4em\relax}{Submit $F\leftarrow\operatorname{Predict}(X,p)$ asynchronously.} \\
17: & \hspace*{1.6em}\parbox[t]{\dimexpr\linewidth-1.6em\relax}{\textbf{end if}} \\
18: & \hspace*{1.6em}\parbox[t]{\dimexpr\linewidth-1.6em\relax}{Execute $P.A[\ell+i]$ non-preemptively.} \\
19: & \hspace*{1.6em}\parbox[t]{\dimexpr\linewidth-1.6em\relax}{Append its duration to $\mathcal T$ and increment $p$.} \\
20: & \hspace*{1.6em}\parbox[t]{\dimexpr\linewidth-1.6em\relax}{\textbf{if} the task has terminated \textbf{then}} \\
21: & \hspace*{2.4em}\parbox[t]{\dimexpr\linewidth-2.4em\relax}{\textbf{return} the execution result} \\
22: & \hspace*{1.6em}\parbox[t]{\dimexpr\linewidth-1.6em\relax}{\textbf{end if}} \\
23: & \hspace*{0.8em}\parbox[t]{\dimexpr\linewidth-0.8em\relax}{\textbf{end for}} \\
24: & \hspace*{0.8em}\parbox[t]{\dimexpr\linewidth-0.8em\relax}{$P\leftarrow\operatorname{await}(F)$ at the handover boundary.} \\
25: & \hspace*{0.8em}\parbox[t]{\dimexpr\linewidth-0.8em\relax}{Append $P.D$ to $\mathcal D$.} \\
26: & \textbf{end while} \\
27: & \textbf{return} the execution result \\
\bottomrule
\end{tabular}
\end{minipage}

\begin{table*}[t]
    \centering
    \begin{minipage}[t]{\columnwidth}
        \caption{Success rate (\%) by evaluation seed for $\pi_{0.5}$ on LIBERO.}
        \label{tab:libero-seed-success}
        \centering
        \begin{tabular*}{\linewidth}{@{\extracolsep{\fill}}l@{}c@{}c@{}c@{}c@{}}
            \toprule
            Method & Seed 1 & Seed 2 & Seed 3 & Mean $\pm$ SD \\
            \midrule
            Fixed-5       & 96.70 & 96.45 & 96.20 & $96.45 \pm 0.25$ \\
            Fixed-10      & 97.65 & 97.20 & 97.15 & $97.33 \pm 0.28$ \\
            RTC           & 96.35 & 96.30 & 96.55 & $96.40 \pm 0.13$ \\
            AutoHorizon   & 97.05 & \textbf{97.25} & 96.85 & $97.05 \pm 0.20$ \\
            AAC           & \textbf{97.80} & 97.20 & \textbf{97.40} & $\boldsymbol{97.47 \pm 0.31}$ \\
            \addlinespace[2pt]
            \rowcolor{myblue!18}\textbf{ACA (ours)} & 96.90 & 96.75 & 96.65 & $96.77 \pm 0.13$ \\
            \bottomrule
        \end{tabular*}
    \end{minipage}\hfill
    \begin{minipage}[t]{\columnwidth}
        \caption{Mean end-to-end task time (s/episode) by seed for $\pi_{0.5}$ on LIBERO.}
        \label{tab:libero-seed-time}
        \centering
        \begin{tabular*}{\linewidth}{@{\extracolsep{\fill}}l@{}c@{}c@{}c@{}c@{}}
            \toprule
            Method & Seed 1 & Seed 2 & Seed 3 & Mean $\pm$ SD \\
            \midrule
            Fixed-5       & 37.241 & 37.431 & 37.311 & $37.328 \pm 0.096$ \\
            Fixed-10      & 29.566 & 29.794 & 29.676 & $29.679 \pm 0.114$ \\
            RTC           & 28.280 & 28.090 & 28.106 & $28.159 \pm 0.105$ \\
            AutoHorizon   & 32.735 & 32.657 & 33.015 & $32.802 \pm 0.188$ \\
            AAC           & 33.058 & 33.348 & 33.086 & $33.164 \pm 0.160$ \\
            \addlinespace[2pt]
            \rowcolor{myblue!18}\textbf{ACA (ours)} & \textbf{24.195} & \textbf{24.299} & \textbf{24.405} & $\boldsymbol{24.300 \pm 0.105}$ \\
            \bottomrule
        \end{tabular*}
    \end{minipage}
\end{table*}

\section{Additional Experimental Details}
\label{app:experiment-details}

\subsection{Simulation Protocols}
For the $\pi_{0.5}$ LIBERO runtime evaluation, each suite contributes 1,500 episodes. We index a case by suite, task, initial state, and seed group $g_s\in\{0,1,2\}$. The simulator seed is $42+g_s$. The policy seed is the first four bytes of the SHA-256 hash of the text \texttt{paper-v1|group|suite|task|state}, interpreted as a little-endian integer and masked to 31 bits. For each task, episodes are traversed in seed-group order and then in initial-state order. Episodes terminate upon benchmark success or when they reach their suite's action limit. Timeouts remain in the denominators for success and timing.

In the documented GR00T N1.7 implementation, each suite uses its frozen checkpoint and four flow updates over a model horizon of 40. ACA evaluates activity on the first 16 positions and the seven action coordinates used by LIBERO. It uses the last three updates and considers legal lengths $1$ through $16$. Each suite fits its own action scales and takes the 95th percentile of aligned eight-action cumulative activity on development resets to set its budget.

The documented LIBERO-Pro protocol covers the language, object, position, and task perturbations across the four LIBERO suites, with 50 initial states and three seed groups per perturbed task. The protocol specifies 24,000 episodes per method. The ACA configuration transfers the $\pi_{0.5}$ LIBERO checkpoint and the calibrated risk and timing parameters, while the latency and action-duration windows still update online.

\subsection{LIBERO Results by Evaluation Seed}
\label{app:libero-seed-results}
Tables~\ref{tab:libero-seed-success} and~\ref{tab:libero-seed-time} give the seed-level results for the six $\pi_{0.5}$ methods in Table~\ref{tab:main}. All six methods use the same frozen checkpoint and matched cases. Seeds 1, 2, and 3 pair environment seeds $(42,43,44)$ with policy base seeds $(0,1,2)$, respectively. Each group covers the same 40 tasks and 50 initial states per task, giving 2,000 episodes per group and 6,000 per method. The final column reports the arithmetic mean and sample standard deviation of the three seed-level values. AAC has the highest mean success rate (97.47\%). ACA has the shortest mean task time in each seed group (24.195--24.405\,s per episode).

\subsection{Real-World Experimental Details}
\label{app:realworld}
\begin{figure*}[p]
    \centering
    \includegraphics[width=\textwidth]{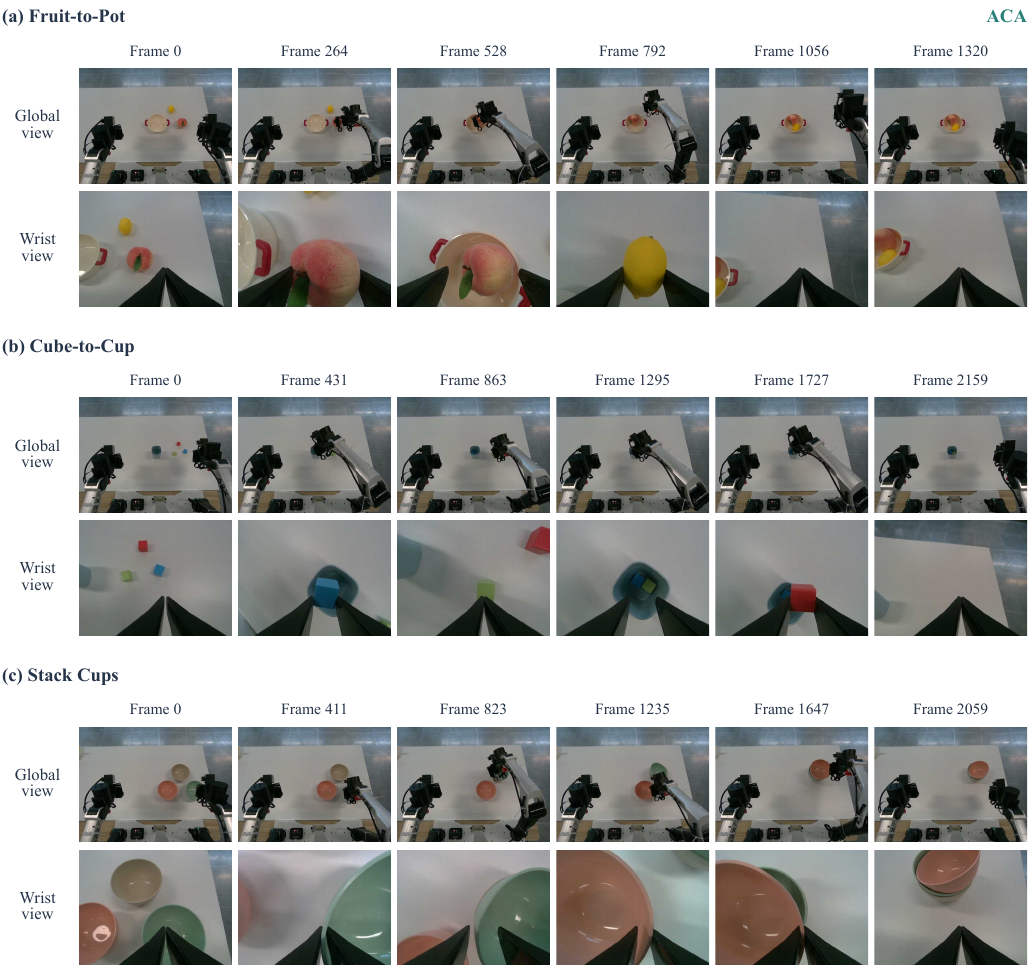}
    \caption{Physical ACA rollouts on Fruit-to-Pot (a), Cube-to-Cup (b), and Stack Cups (c). Each task shows one episode selected to illustrate the manipulation sequence. The six columns sample evenly spaced stored frame indices, including the first and last frames. Each column pairs the global view (top) with the right-wrist view (bottom) at the same stored index.}
    \label{fig:qual_realworld}
\end{figure*}

We collect 100 demonstrations for each task by ALOHA-style leader--follower teleoperation. An operator moves the leader arm, which controls the follower. Starting from pretrained $\pi_{0.5}$, we fine-tune all parameters independently for each task for 10,000 steps. Training uses four NVIDIA A800 GPUs, a batch size of 16 per GPU (64 total), and a learning rate of $2.5\times10^{-5}$. The three task-specific checkpoints are used for the ACA executions shown in Fig.~\ref{fig:qual_realworld}.

Each method is evaluated on 50 trials per task on the ARX X5. The reported percentages in Table~\ref{tab:realworld} correspond to 36 and 40 successes for the baseline and ACA on Fruit-to-Pot, 32 and 34 on Cube-to-Cup, and 30 and 33 on Stack Cups. Each task contributes equally to the reported averages. The overall speedup divides the baseline's average task time by ACA's average task time.

\section{Additional Runtime Analysis}
\label{app:runtime_analysis}

\paragraph{Execution-length distribution.}
\label{sec:analysis}
In the isolated-GPU $\pi_{0.5}$ LIBERO runtime trace, ACA selects a mean prefix length of 5.63 across 171,516 adopted chunks. The modal length is six (45.44\%), and lengths five through seven account for 91.54\%. Of the 6,000 terminal chunks, 4,901 end before exhausting the selected prefix, bringing the actual mean to 5.55 executed actions per chunk.

\paragraph{Boundary waiting.}
At an ordinary nonterminal handover, we record $[t_{n+1}^{\mathrm{ready}}-t_n^{\mathrm{end}}]_+$ as the boundary wait. If replanning is required, the wait at that boundary extends until the feasible fresh prediction becomes ready. The runtime records contain no expired predictions, risk rejections, or synchronous replans. Bootstrap latency is included in task time, while neither bootstrap nor terminal draining contributes to boundary waiting.

There are 46{,}373 positive waits over 165{,}516 nonterminal handovers (28.02\%), averaging 34.63\,ms when a wait occurs. Accumulated waiting averages 0.268\,s per episode and accounts for 1.10\% of pooled task time.

\begin{figure}[htbp]
    \centering
    \includegraphics[width=\linewidth]{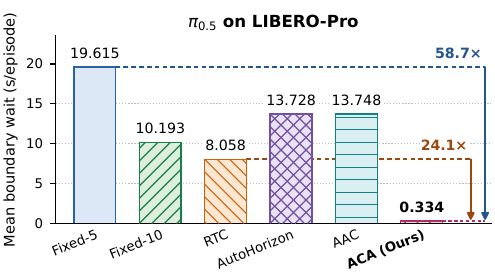}
    \caption{Boundary waiting for $\pi_{0.5}$ on LIBERO-Pro. Bars show cumulative boundary wait averaged over episodes. Each multiplier is the baseline mean wait divided by the ACA mean wait.}
    \label{fig:libero-pro-boundary-wait}
\end{figure}

\paragraph{Boundary waiting on LIBERO-Pro.}
Figure~\ref{fig:libero-pro-boundary-wait} extends the LIBERO comparison in Fig.~\ref{fig:boundary_wait} to LIBERO-Pro. ACA has the lowest mean boundary wait at 0.334\,s per episode, followed by RTC at 8.058\,s. Fixed-5 records 19.615\,s per episode. Compared with RTC, ACA spends 7.724\,s less per episode waiting for the next chunk, a 95.9\% reduction. Table~\ref{tab:libero_pro} reports mean end-to-end task times of 34.34\,s for ACA and 43.41\,s for RTC, a difference of 9.07\,s per episode.

\paragraph{Client-side computation.}
The mean time to compute tail activity is 0.110\,ms per recorded request (174{,}993 requests, 95th percentile 0.143\,ms). Feasible-prefix selection and request-offset selection take means of 0.052 and 0.123\,ms per recorded chunk, respectively (171{,}516 chunks, 95th percentiles 0.071 and 0.135\,ms). These are individual client-side measurements. In particular, activity computation can overlap action execution and is already included in the request-to-readiness interval.

\section{Qualitative Simulation Rollouts}
\label{app:qualitative}
\begin{figure*}[p]
    \centering
    \includegraphics[width=\textwidth]{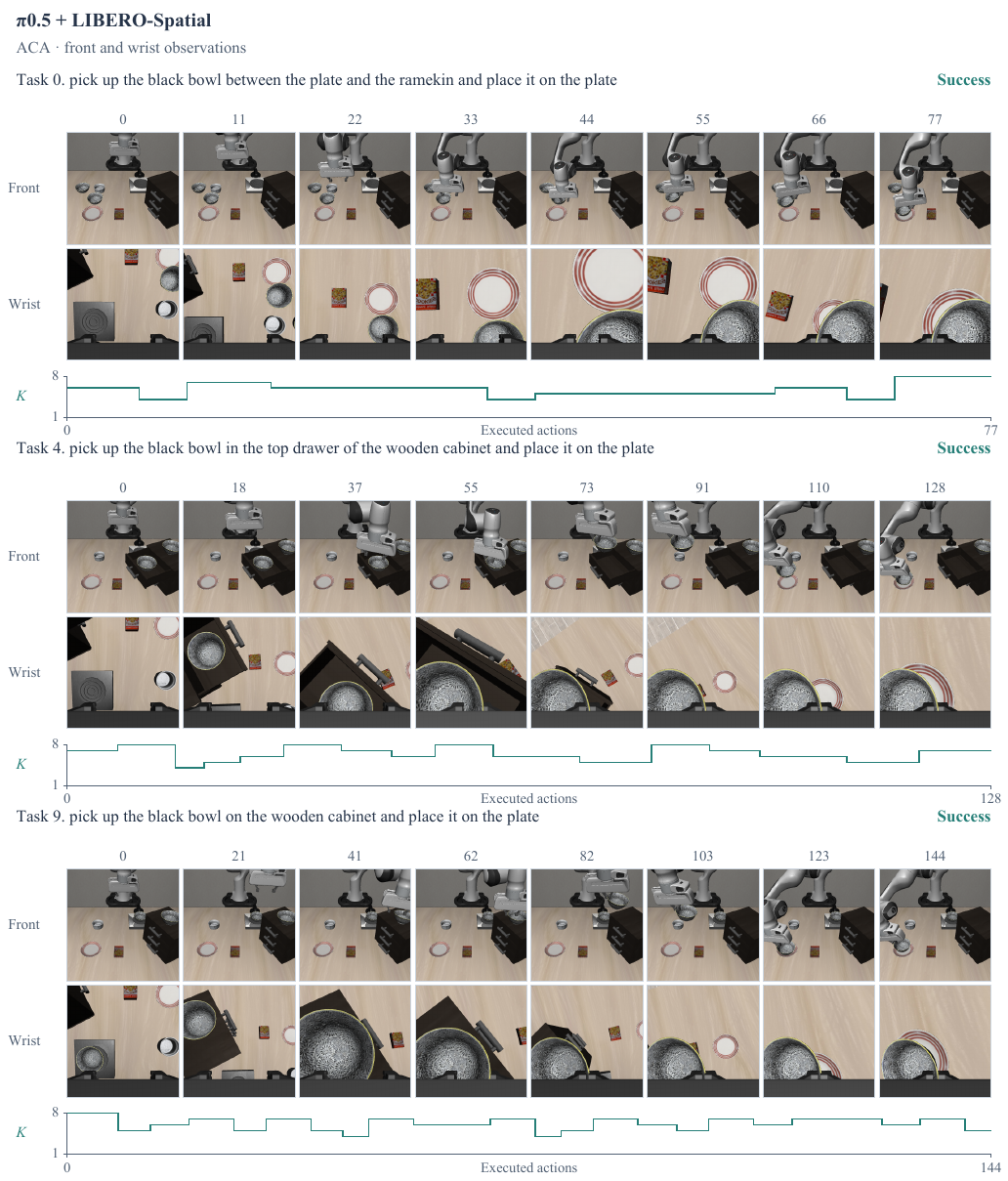}
    \caption{ACA rollouts with $\pi_{0.5}$ on LIBERO-Spatial. Each task shows eight paired front and wrist views sampled by executed-action count. The step plot shows the selected length $K_n$ over each chunk's executed-action span.}
    \label{fig:qual_spatial}
\end{figure*}

\begin{figure*}[p]
    \centering
    \includegraphics[width=\textwidth]{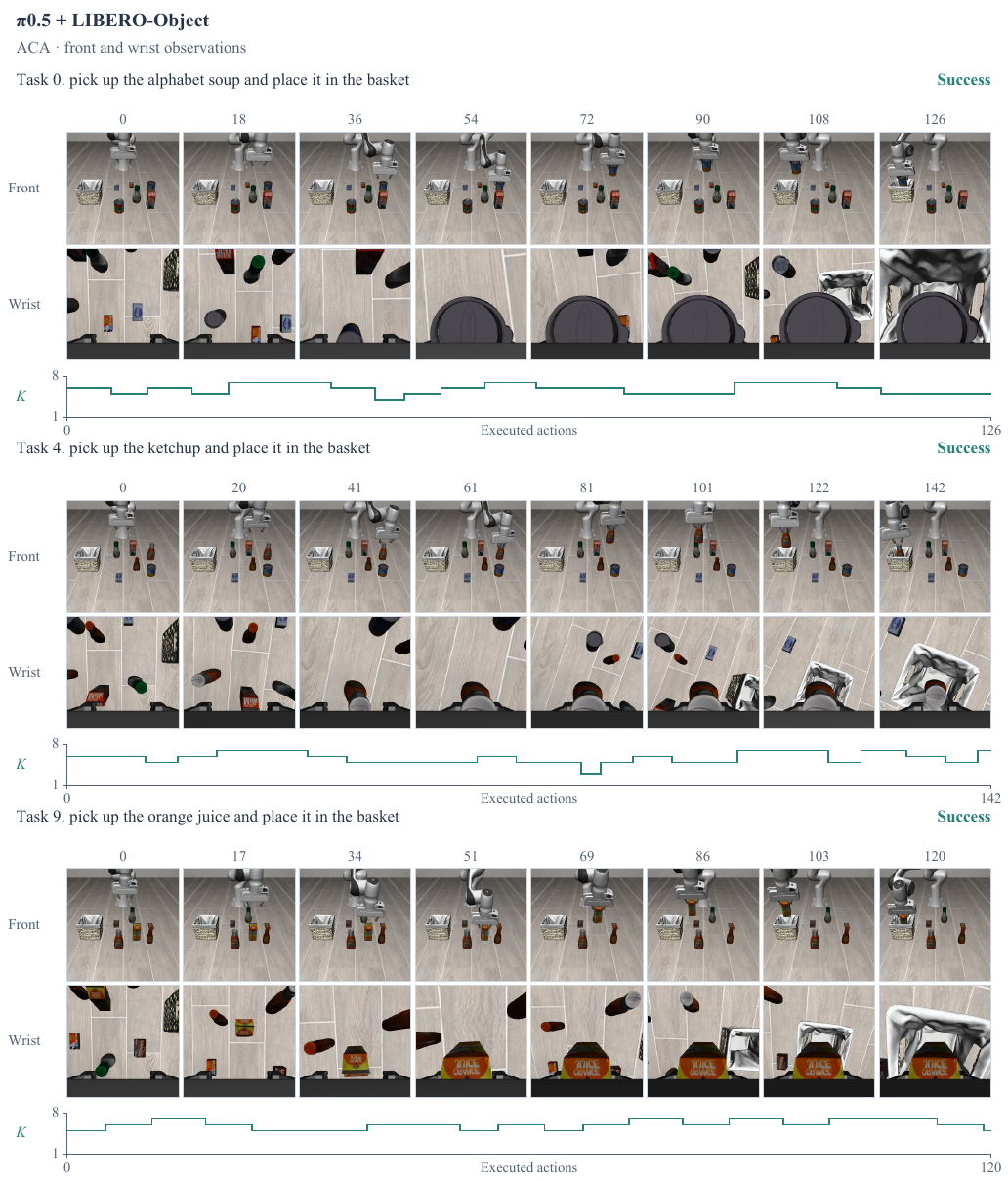}
    \caption{ACA rollouts with $\pi_{0.5}$ on LIBERO-Object. Each task shows eight paired front and wrist views sampled by executed-action count. The step plot shows the selected length $K_n$ over each chunk's executed-action span.}
    \label{fig:qual_object}
\end{figure*}

\begin{figure*}[p]
    \centering
    \includegraphics[width=\textwidth]{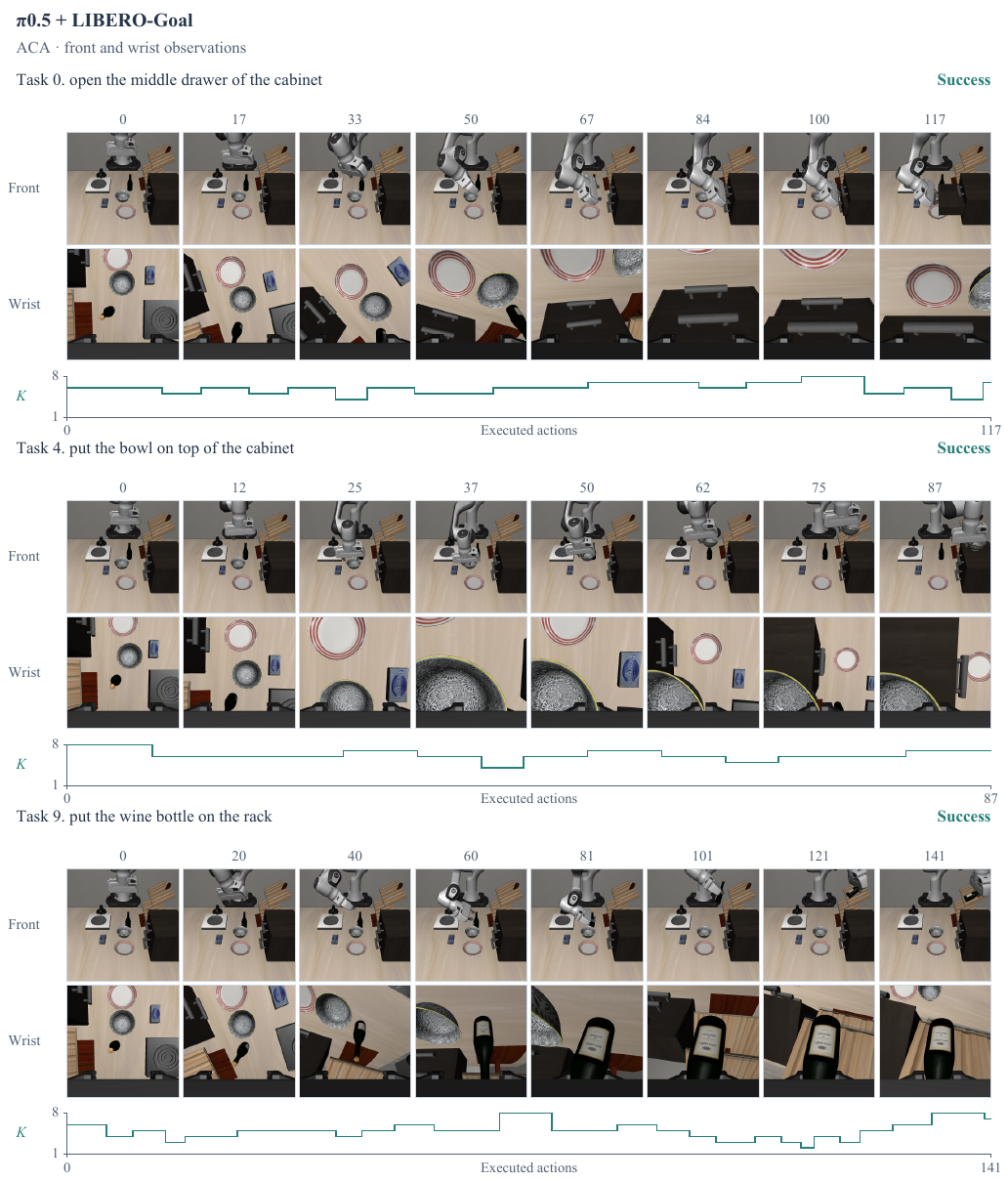}
    \caption{ACA rollouts with $\pi_{0.5}$ on LIBERO-Goal. Each task shows eight paired front and wrist views sampled by executed-action count. The step plot shows the selected length $K_n$ over each chunk's executed-action span.}
    \label{fig:qual_goal}
\end{figure*}

\begin{figure*}[p]
    \centering
    \includegraphics[width=\textwidth]{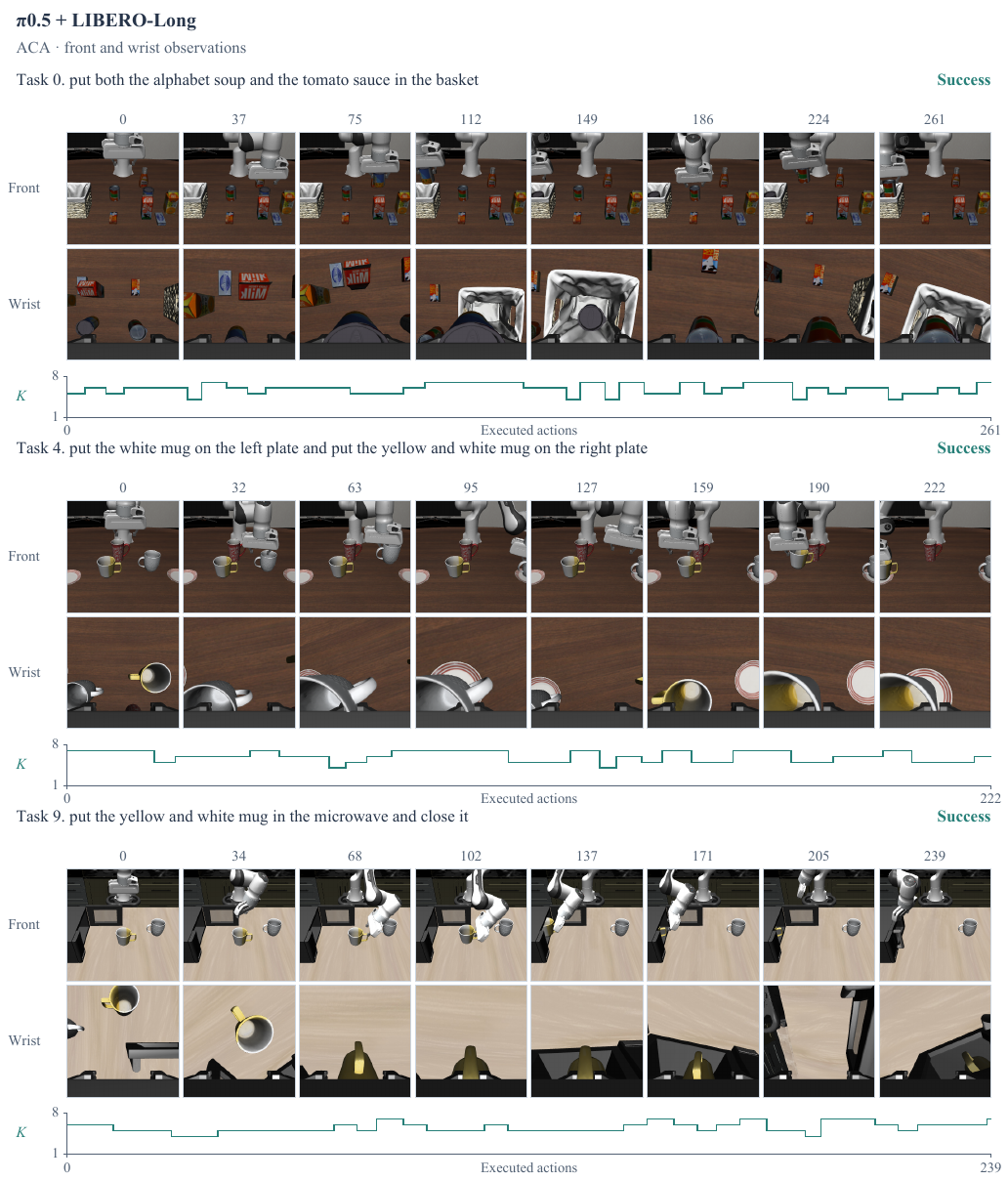}
    \caption{ACA rollouts with $\pi_{0.5}$ on LIBERO-Long. Each task shows eight paired front and wrist views sampled by executed-action count. The step plot shows the selected length $K_n$ over each chunk's executed-action span.}
    \label{fig:qual_long}
\end{figure*}

Figures~\ref{fig:qual_spatial}--\ref{fig:qual_long} show ACA rollouts with the same frozen $\pi_{0.5}$ policy and risk configuration as the LIBERO runtime evaluation. Before recording, we select tasks 0, 4, and 9 in each suite with seed group 0 and initial state 0. All 12 recorded episodes are shown and all succeed.

We copy the front and wrist observations at settling completion and after every simulator step. The eight displayed columns use the nearest observations to uniformly spaced action indices, including both endpoints. Each curve plots $K_n$ over the actions actually executed in that chunk, including any shortened terminal span. Copying observations can affect wall-clock scheduling.

In LIBERO-Object task~0 (Fig.~\ref{fig:qual_object}), the robot places the alphabet soup in the basket in 126 actions across 22 chunks. In LIBERO-Long task~0 (Fig.~\ref{fig:qual_long}), it places both the soup and the tomato sauce in the basket in 261 actions across 46 chunks. The final chunk in the latter rollout starts at index 257 with $K_n=7$. The task succeeds at index 261, so the last segment spans only four executed actions.

\end{document}